\documentclass[lettersize,journal]{IEEEtran}
\usepackage{cite}
\usepackage{amsmath,amssymb,amsfonts}
\usepackage{algorithmic}
\usepackage{graphicx}
\usepackage{textcomp}
\usepackage{xcolor}
\usepackage{booktabs}
\usepackage{multirow}
\usepackage[caption=false,font=normalsize,labelfont=sf,textfont=sf]{subfig}
\usepackage[table]{xcolor}
\usepackage{makecell}
\usepackage{hyperref}

\usepackage{adjustbox}

\begin{document}

\bstctlcite{IEEEexample:BSTcontrol}

\title{Proxy-Robust Training-free Detection of LLM-Generated Text via  Calibrated \\ Neuron-Level Evidence}

\author{Jinghao~An,
        Yihuai~Xu,
        Yongwei~Wang, ~\IEEEmembership{Member,~IEEE,}
        Yu~Zhao,
        Xin~Ding, ~\IEEEmembership{Member,~IEEE,} \\
        Jianfeng~Dong, ~\IEEEmembership{Member,~IEEE,}
        and~Fei~Wu,~\IEEEmembership{Senior Member,~IEEE}
 \thanks{J. An, Y. Wang, Y. Zhao and F. Wu are with Zhejiang University at Hangzhou, China. Y. Xu is with Wuhan University, X. Ding is with Nanjing University of Information Science and Technology at Nanjing, China, and J. Dong is with Zhejiang Gongshang University at Hangzhou, China. Corresponding to: \{yongwei.wang, yuzhao, wufei\}@zju.edu.cn.}
 \thanks{Manuscript received October 10, 2026}}

\maketitle

\begin{abstract}
Reliable detection of LLM-generated text is increasingly important for mitigating misinformation, academic misconduct, and other integrity risks. In black-box settings, training-free detectors typically adopt an accessible LLM as a proxy to score a text with its probability sequence or representations derived from the proxy. However, probability-based evidence can vary sharply with selected proxy LLMs, while existing representation-based methods aggregate entire hidden layers and thereby entangle generation-related evidence with content- and domain-dependent variations. This work introduces Neurons-Detect, a training-free detector that localizes detection evidence from a sparse set of neurons in the gate pre-activation space of a proxy LLM. Without specifically optimizing a detector, we leverage a small labeled calibration set of human-LLM text pairs to identify human-sensitive and LLM-sensitive neurons through pairwise contrast and cross-pair consensus. It then constructs class-conditional activation prototypes and scores a test text by its relative distance to the two prototypes. The same calibration procedure can be applied to different accessible proxy models, allowing the detector to exploit model-specific representations while maintaining a general detection pipeline. Experiments over multiple domains, source LLMs, proxy-model families, input lengths, paraphrasing attacks, and languages demonstrate that Neurons-Detect consistently outperforms representative training-based and training-free detectors by a large margin, establishing a new state-of-the-art benchmark in LLM-generated text detection. 

\end{abstract}


\IEEEpeerreviewmaketitle

\section{Introduction}

\IEEEPARstart {L}{arge} language models~\cite{b1,b2,b3} can now generate fluent and persuasive texts at scale, substantially lowering the costs of producing news articles, social media posts, and other forms of written content \cite{kobak2025llmwriting,bai2025llmpersuasion}. However, the convenience also facilitates the production and dissemination of misinformation, copyright infringement, academic misconduct etc. Reliable detection of LLM-generated text is therefore essential for information authenticity and governance of human-centered artificial intelligence~\cite{ma2026misinformation}.

Existing detection approaches can be broadly categorized into active and passive detection paradigms. Active detection methods, represented by watermarking, embed verifiable signals into the generation process~\cite{dathathri2024synthid,liang2025watermark}. Despite their effectiveness, they require access to and cooperation from the source model or model generation services. This assumption is often unavailable in adversarial settings, particularly for malicious purpose generation with open-weight LLMs. Moreover, watermarks can be weakened by rewriting or removal attacks~\cite{dathathri2024synthid,liang2025watermark}. In contrast, passive detection determines whether a text is human-written or LLM-generated only from the observed text, without requiring access to the source model. 

Passive detection methods are commonly classified as training-based and training-free approaches. Training-based methods learn a classifier from a large corpus of labeled human-written and LLM-generated texts~\cite{b4,b5,b6}. While effective under matched conditions, they can be costly to update, and the detection performance may degrade significantly when the writing domains and source models differ from the training distributions~\cite{wu2025survey}. In contrast, training-free methods avoid optimizing a supervised classifier. Typically, they utilize an accessible LLM as a proxy model to extract discriminative evidence from the given text, and we term such a paradigm as proxy-model-based (PMB) detection. The proxy need not be the unknown source model, hence making PMB detectors attractive in black-box detection. 

Nevertheless, recent studies~\cite{detectrouter} show that a major challenge of most PMB detectors is that their reliability depends strongly on the chosen proxy model. As a representative type of existing PMB methods, probability-based detection generally constructs a statistic score from the token probability sequence derived from a proxy model, including DetectGPT~\cite{detectgpt}, Fast-DetectGPT~\cite{fastdetectgpt}, Lastde~\cite{lastde}, and DNA-DetectLLM~\cite{dnallm}. These methods rely on an implicit assumption that the source and proxy models preserve similar statistical regularities. However, in practice, the token statistics can differ substantially for models even with comparable generation capabilities. Consequently, replacing a proxy can significantly alter the score distribution, producing substantially different results on the same dataset. The proxy dependence is particularly problematic in real deployments, where the optimal accessible proxy may not be known in advance. 

Recently, feature-based PMB methods are emerging and offer a promising alternative because latent representations can encode semantics and informative behavioral properties beyond next-token probabilities. Typical methods such as TextFluoroscopy~\cite{TextFluoroscopy} and RepreGuard~\cite{repreguard} construct detection features from hidden representations of one or more layers of a proxy. Nevertheless, they typically treat the entire layer or the projection of a layer as the unit of evidence. Such coarse representations inevitably entangle generation-related signals with variations caused by other nuisance factors such as domain and length. 

This observation motivates a key research question: \textit{Can we identify a finer-grained form of evidence that is sufficiently selective to suppress nuisance factors, yet sufficiently robust to support reliable detection across different proxy models}? We investigate this problem from a neuron-level perspective. Instead of assuming all dimensions as equally informative of a hidden layer, we explore an intriguing hypothesis: a small subset of feedforward network (FFN) neurons exhibits consistent and directional activation differences between human-written and LLM-generated text. 

We introduce Neurons-Detect, a proxy-model-agnostic (PMA) LLM-generated detector based on sparse neuron-level evidence. Here, PMA implies that, under a fixed calibration protocol, the detector's performance should remain robust for different proxy models. It is worth mentioning that PMA does not assume that neuron indices are aligned across proxy models, nor does it mean that calibration is unnecessary for a new proxy. Rather, the same neuron-level discovery procedure is applied within each proxy model's own representation space. 

Neurons-Detect works on the gate pre-activation space of gated FFNs, a module widely adopted in modern open-weight LLMs. In this space, more specifically, Neurons-Detect first measures token-aggregated activation behavior for individual gate neurons with a limited set of human/AI text pairs as a calibration set. It then identifies human-sensitive and LLM-sensitive neurons leveraging pairwise contrast and cross-pair consensus. These neurons define compact class-conditional activation prototypes, and a text is classified based on its relative distance to the human and LLM prototypes. Neurons-Detect is a training-free detector, since no classifier is trained and no detector parameters are optimized by gradient descent during the detector construction. Those numerous paired texts are used only for discovering sensitive neurons and estimating prototypes. When a new accessible proxy is selected, Neurons-Detect can readily repeat this calibration procedure in this proxy's internal representation space.     

Table~\ref{tab:paradigm_comparison} summarizes the distinctions between Neurons-Detect and representative PMB approaches. Probability-based detectors require no labeled calibration data, but they rely on proxy-dependent token distributions. Existing feature-based methods exploit richer representations, yet still encounter limited evidence granularity due to coarse layer-level representations. In contrast, Neurons-Detect leverages a small calibration set to localize a sparse and interpretable neuron subspace, thereby reducing the impacts of generation-irrelevant representations and improving robustness to different proxy models.


\begin{table}[t]
\centering
\caption{
Comparison of representative training-free detection methods. ``Proxy robustness'' refers to empirical stability with different proxy models under the same evaluation protocol.
}
\label{tab:paradigm_comparison}
\small
\setlength{\tabcolsep}{3.5pt}
 \begin{adjustbox}{width=0.47\textwidth} 
\begin{tabular}{lccc}
\toprule
\textbf{Aspect} 
& \makecell{\textbf{Proability-}\\\textbf{based}} 
& \makecell{\textbf{Layer-level}\\\textbf{feature-based}} 
& \makecell{\textbf{Neurons-}\\\textbf{Detect}} \\
\midrule
Calibration labels 
& None 
& Few 
& Few \\
Evidence granularity 
& Token probabilities 
& Full layer features 
& Selected neurons \\
Proxy robustness 
& Often low 
& Moderate 
& High \\
Evidence attribution 
& Limited
& Layer-level 
& Neuron-level \\
\bottomrule
\end{tabular}
\end{adjustbox}
\end{table}

Extensive experiments demonstrate the effectiveness of the proposed method. Specifically, Neurons-Detect achieves an average AUROC of \textbf{99.89\%} across different domain--source model settings, outperforming compared training-based, probability-based, and layer-level feature-based detectors. More importantly, the proposed method maintains an average AUROC of \textbf{99.32\%} with ten typical open-weight LLMs as proxies, outperforming existing state-of-the-art baselines by more than 5.22\%. In addition, Neurons-Detect exhibits strong robustness under paraphrasing attacks, varying input lengths, cross-lingual detection, and sensitive-neuron-selection settings. 




Our major contributions can be summarized as follows:

\begin{itemize}


    \item We identify proxy-model robustness as a central challenge for training-free LLM-generated text detection, and reveal an intriguing finding that a sparse set of sensitive neurons widely exists for robust detection evidence across different proxy model families. 


    \item We propose Neurons-Detect, a training-free detection framework that retains strong robustness under proxy replacements.  It first discovers Human- and LLM-sensitive neurons via token-level activation behavior analysis, then constructs class-conditional activation prototypes and achieves detection with prototype distance scores.


    \item We conduct extensive experiments to evaluate the detection effectiveness and robustness to different source models, proxy-model families, paraphrasing attacks, text lengths, and languages. Experimental results demonstrate that Neurons-Detect consistently achieves state-of-the-art detection performance. Crucially, it substantially reduces performance degradation by proxy-model replacements compared to existing training-free detectors. 
 

\end{itemize}

\section{RELATED WORK}

Reliable detection of LLM-generated text is crucial for mitigating potential risks such as misinformation, academic misconduct, and copyright disputes. This work focuses on passive detection, where existing detectors can be broadly categorized into {training-based} and {training-free} approaches. Training-free methods can be further grouped into {probability-based} and {feature-based} methods, depending on whether they construct detection evidence from probability distributions or internal representations of proxy models.

\subsection{Training-based Methods}

Training-based methods typically train supervised classifiers to distinguish human-written texts from LLM-generated texts. For example, OpenAI Text Classifier~\cite{b5} trains a detector using synthetic texts generated by multiple LLMs, while GPT-Sentinel~\cite{b13} trains RoBERTa~\cite{b14}- and T5~\cite{b15}-based classifiers on the OpenGPTText dataset. Other methods incorporate auxiliary information or specialized training mechanisms to learn more robust discriminative cues. CoCo~\cite{b16} combines graph structures with contrastive learning to capture internal textual coherence. LLMDet~\cite{b17} incorporates perplexity information from proxy models to distinguish different generation sources. MPU~\cite{b18} adopts positive-unlabeled learning to reduce the impact of labeling uncertainty in short-text scenarios, and RADAR~\cite{radar} improves robustness against rewriting and perturbation attacks through adversarial training. Despite their effectiveness, training-based methods usually require labeled training data and may suffer from domain shifts when the generator, writing domain, or attack strategy changes.

\subsection{Training-free Methods}

\subsubsection{Probability-Based Methods}Probability-based methods detect LLM-generated text by exploiting probability distributions or likelihood-related statistics produced by a proxy language model. Early methods use token-level likelihood, rank, or entropy-based statistics to capture the abnormality of generated texts, such as Likelihood, LogRank, GLTR~\cite{b20}, and DetectLRR~\cite{b21}. Another line of work estimates distributional discrepancy through perturbation or sampling. DetectGPT~\cite{detectgpt} detects generated text by measuring the curvature of the log-probability function around perturbed samples, inspiring subsequent perturbation-based methods such as DetectNPR~\cite{b21} and DNA-GPT~\cite{b22}. However, generating and scoring perturbed samples introduces substantial computational overhead. To improve efficiency, Fast-DetectGPT~\cite{fastdetectgpt} replaces perturbation with sampling-based discrepancy estimation, significantly accelerating detection. Recent methods further explore different proxy-model scoring strategies. Binoculars~\cite{binoculars} compares scores from two language models, Lastde~\cite{lastde} models local temporal dynamics and global statistical patterns of token probability sequences, and DNA-DetectLLM~\cite{dnallm} constructs a DNA-inspired mutation-repair process to capture behavioral differences between human-written and LLM-generated texts.

Despite their effectiveness, probability-based methods fundamentally rely on probability statistics derived from proxy models. Their detection performance can therefore be sensitive to the choice of proxy model, especially when the proxy model and the source model exhibit mismatched statistical behaviors. This motivates the exploration of more stable detection evidence beyond token probability distributions.

\subsubsection{Feature-Based Methods}Feature-based methods detect LLM-generated text by exploiting the hidden representations of proxy LLMs. This line of work is motivated by the observation that LLMs contain rich internal signals related to linguistic and behavioral properties, such as language-related neurons~\cite{b24} and emotion-related representation regions~\cite{b25}. Representative feature-based detectors include TextFluoroscopy~\cite{TextFluoroscopy} and RepreGuard~\cite{repreguard}. TextFluoroscopy extracts hidden representations and selects a discriminative layer for classification, while RepreGuard applies PCA to hidden states across layers to obtain representation-based detection scores. Although these methods show that hidden representations are useful for distinguishing human-written and LLM-generated texts, they mainly rely on coarse layer-level features. Such representations may entangle detection-relevant signals with content, topic, style, and other nuisance factors.

\begin{figure*}[t]
    \centering
    \includegraphics[width=\linewidth]{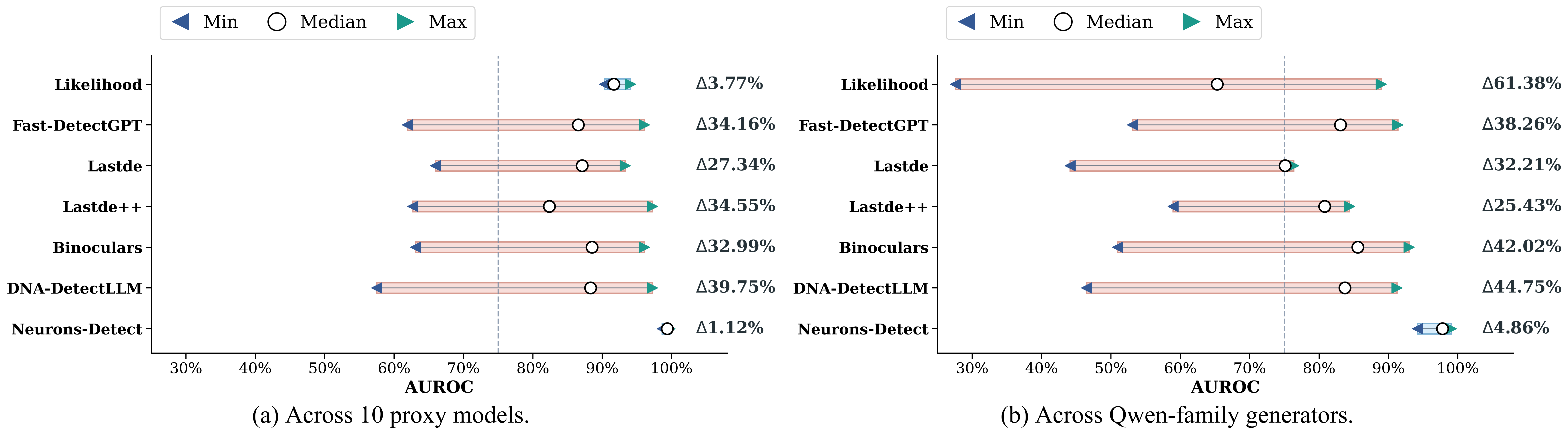}

    \caption{Sensitivity of probability-based methods to proxy replacement on the RealDet benchmark subset. 
    (a) For each method, the bar spans the minimum to maximum AUROC achieved across ten proxy models, and the circle marker denotes the median. 
    (b) The same analysis for texts generated by different Qwen-family models using a fixed proxy model for detection. 
    The percentage on the right denotes the performance gap between the best and worst setting for each method.}
    \label{fig:proxy_variance}
\end{figure*}

\begin{figure*}[t]
    \centering
    \includegraphics[width=\linewidth]{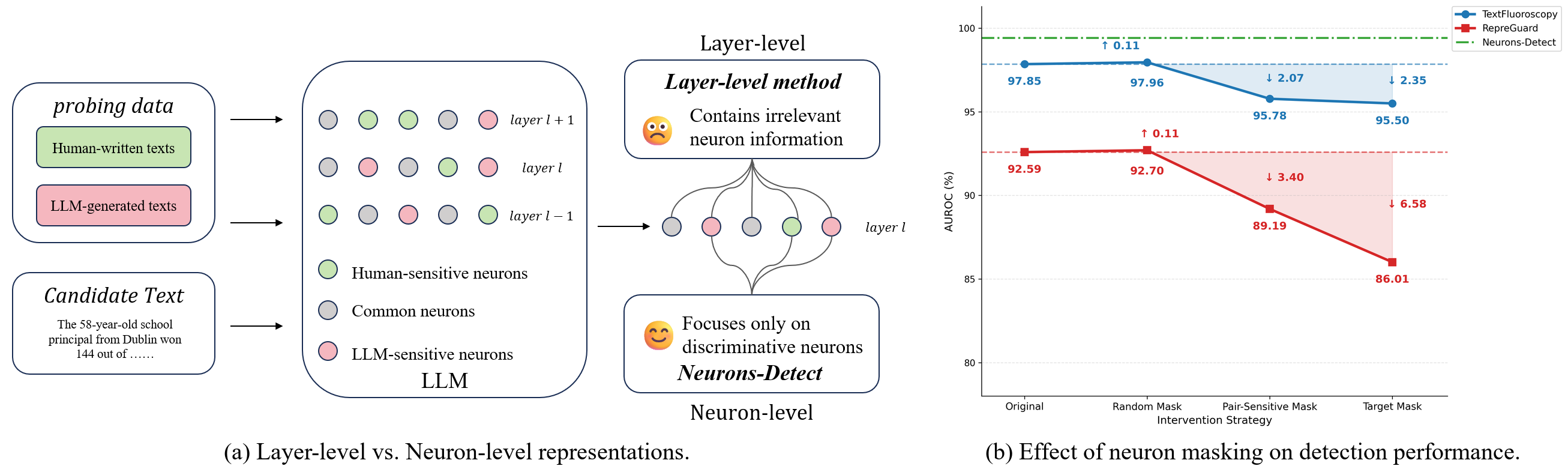}

    \caption{Layer-level masking analysis of feature-based detectors. (a) Layer-level methods aggregate information across all neurons, including signals irrelevant to detection, whereas Neurons-Detect focuses on discriminative neurons.
    (b) As masking becomes more targeted (from random to pair-sensitive to target-sensitive neurons), the AUROC of existing detectors decreases.}
    
    \label{fig:mask_strategy}
\end{figure*}

\section{Limitations of Existing Methods}

Existing training-free detection approaches often leverage a proxy model to extract discriminative cues of two markedly different granularity levels, i.e. token probability sequences and whole-layer hidden representations. While both typical forms of evidence can be useful, our analysis reveals two key limitations: probability-based scores can be highly sensitive to proxy model selections, and layer-level feature-based scores can obscure discriminative signals with irrelevant feature representations. 



Probability-based detectors evaluate a candidate text through the token probabilities induced by a selected proxy model. Therefore, the effectiveness of such approaches depends not only on the candidate texts, but also on the relationship between the proxy model and the unknown source model. To quantify this effect, we evaluate several representative probability-based detectors on a fixed subset of the RealDet benchmark \cite{RealDet}. The subset contains 500 randomly selected human-LLM text pairs, and the evaluation is fixed while we only replace proxy models. Figure \ref{fig:proxy_variance}(a) shows the resulting AUROC ranges across ten accessible proxy models. We can observe that the performance of several typical detectors changes significantly under proxy replacement, verifying their strong performance dependence on proxy model selections. Figure \ref{fig:proxy_variance}(b) further examines this issue across texts generated by different source models within the same model family, with a fixed proxy model for detection. Still, we can observe markedly different detection performance, indicating that the proxy model alone is not sufficient to determine detection reliability. This limitation implies that probability-based statistics are often tightly coupled to the conditional distributions of the selected proxy model.

Feature-based methods partially alleviate the above instability issue by using hidden representations rather than token probabilities. Hidden states are informative, often well preserving overall semantic and discourse structures that are less affected by local token variations. This also helps explain their stronger resilience \cite{Remodetect,fang2025secretly} to rewriting-style attacks. Nevertheless, we observe that these existing methods usually construct detection statistics from the entire layer-level hidden states \cite{repreguard,TextFluoroscopy}. As illustrated in Figure~\ref{fig:mask_strategy}(a), existing feature-based detectors entangle discriminative signals simultaneously with irrelevant signals such as content, topic, length, style, and local contextual variation, hence introducing substantial nuisance variation. We investigate this issue via neuron-masking interventions. Specifically, we mask progressively more targeted neurons in the proxy model during detection, and then measure the resulting AUROC changes of each detector on the RealDet subset \cite{b36}. Figure~\ref{fig:mask_strategy}(b) compares the effects of three masking strategies: random masking, pair-sensitive masking, and global target-sensitive masking. 
As the masking strategy becomes increasingly targeted, the masked neurons shift from random non-target neurons, to pair-sensitive neurons selected during feature extraction for each human--LLM text pair, and further to the globally identified target-sensitive neurons proposed in this work. 
Compared with the original setting, random masking slightly improves performance, suggesting that suppressing detection-irrelevant neurons may reduce noise. Pair-sensitive masking leads to a moderate performance drop, as it only captures local discriminative signals within each text pair rather than the complete set of global target-sensitive neurons. In contrast, masking the global target-sensitive neurons causes the largest degradation, indicating that the most critical detection evidence is concentrated in these neurons. We hypothesize that this phenomenon stems from the mixed nature of layer-level hidden states. They are composite representations formed after multiple rounds of token-neuron nonlinear interactions \cite{AMI_survey,SparseProbing}, where a small number of stable discriminative neurons can be diluted by many task-irrelevant or sample-specific dimensions. Therefore, merely extracting layer-level features to construct detection statistics is insufficient.



These observations reveal a key limitation of existing training-free black-box detectors. Probability-based approaches can be unstable to proxy model selection, whereas layer-level feature methods can dilute the discriminative detection cues. Therefore, a robust proxy-model-based detector should leverage evidence that is more stable than token probability statistics and more localized than layer-level hidden representations.

\section{METHODOLOGY}



Neurons-Detect consists of three main stages. First, we characterize neuron-level responses in the gating branch of gated feed-forward networks (FFNs). Second, we identify human-sensitive and LLM-sensitive neurons through pairwise activation contrast and cross-pair consensus selection. Finally, we construct class-conditional activation prototypes and derive the detection score based on normalized prototype distances.

\subsection{Neuron Representation in Gated FFNs}

Modern LLMs are predominantly built upon the Transformer architecture, where each layer contains a multi-head attention (MHA) sublayer followed by a position-wise feed-forward network (FFN). The MHA sublayer contextualizes token representations, while the subsequent FFN transforms them through a high-dimensional intermediate space. Unlike layer-level hidden representations that aggregate information across feature dimensions, the FFN intermediate space provides access to individual activation channels before projection back to the hidden dimension, thereby enabling finer-grained analysis of discriminative neuron responses associated with human-written and LLM-generated texts.

A widely adopted FFN design in recent Transformer-based LLMs is the \textit{gated feed-forward network}, in which one projection branch is modulated by an activation-based gating branch. Representative implementations include \textit{SwiGLU} and \textit{GeGLU}, which share the same gated computation structure but employ different activation functions.

Given an input sequence tokenized into \(n\) tokens, let \(X^{(l)} \in \mathbb{R}^{n \times d}\) denote the token representations entering the FFN sublayer at Transformer layer \(l\), where \(d\) is the hidden dimension. For a gated FFN, we denote the projection matrices by \(W_{\mathrm{gate}}^{(l)}, W_{\mathrm{up}}^{(l)} \in \mathbb{R}^{d \times d_{\mathrm{ff}}}\) and \(W_{\mathrm{down}}^{(l)} \in \mathbb{R}^{d_{\mathrm{ff}} \times d}\), where \(d_{\mathrm{ff}}\) denotes the intermediate FFN dimension. The FFN output at layer \(l\) is computed as
\begin{equation}
\mathrm{FFN}^{(l)}(X^{(l)})=
\Big(
\phi\!\left(X^{(l)}W_{\mathrm{gate}}^{(l)}\right)
\odot
\left(X^{(l)}W_{\mathrm{up}}^{(l)}\right)
\Big)
W_{\mathrm{down}}^{(l)},
\label{eq:ffn_computation}
\end{equation}
where \(\phi(\cdot)\) denotes the activation function in the gating branch and \(\odot\) denotes element-wise multiplication. In particular, \(\phi=\mathrm{SiLU}\) corresponds to SwiGLU, whereas \(\phi=\mathrm{GELU}\) corresponds to GeGLU.

We define the gate pre-activation matrix at layer \(l\) as
\begin{equation}
G^{(l)} = X^{(l)}W_{\mathrm{gate}}^{(l)},
\label{eq:gate_preactivation}
\end{equation}
where \(G^{(l)} \in \mathbb{R}^{n \times d_{\mathrm{ff}}}\). We treat each dimension of this gating pre-activation space as a \textbf{neuron}. Specifically, the \(j\)-th neuron at layer \(l\) is represented by
\begin{equation}
G_{:,j}^{(l)} \in \mathbb{R}^{n},
\end{equation}
which represents its pre-activation responses over the input tokens. Accordingly, each Transformer layer contains \(d_{\mathrm{ff}}\) gate neurons, and an LLM with \(L\) layers contains \(Ld_{\mathrm{ff}}\) such neurons in total.

\subsection{Discovery of Human- and LLM-Sensitive Neurons}

Our neuron discovery procedure is based on the following hypothesis: \textit{a sparse subset of neurons exhibits consistently different token-level activation behavior between human-written and LLM-generated texts}. Given a calibration set of \(M\) aligned human–LLM text pairs, our neuron discovery procedure consists of three steps: token-aggregated activation profiling, pairwise activation contrast, and cross-pair consensus selection.

\textbf{Token-aggregated activation signatures.}
To obtain a length-normalized summary of token-wise neuron responses, we characterize each neuron by the frequency with which its gate pre-activation is positive. For a text \(x\) containing \(n_x\) tokens, we define the positive pre-activation frequency of neuron \(j\) at layer \(l\) as
\begin{equation}
p_{j}^{(l)}(x)
=
\frac{1}{n_x}
\sum_{t=1}^{n_x}
\mathbf{1}\!\left(G_{t,j}^{(l)}(x)>0\right),
\label{eq:positive_activation_frequency}
\end{equation}
where \(\mathbf{1}(\cdot)\) is the indicator function. This statistic measures the proportion of tokens for which the neuron enters its positive pre-activation regime. By aggregating token-wise binary activation states and normalizing by the sequence length, \(p_{j}^{(l)}(x)\) provides a compact neuron-level activation signature for the input text.

We next compare these neuron-level activation signatures within aligned human--LLM text pairs to identify directional activation differences.

Consider the \(m\)-th human--LLM text pair, denoted by
\begin{equation}
\left(x_{H}^{(m)},x_{L}^{(m)}\right),
\end{equation}
where \(x_{H}^{(m)}\) is human-written and \(x_{L}^{(m)}\) is its corresponding LLM-generated text. Their gate pre-activation matrices at layer \(l\) are denoted by
\begin{equation}
G_{H,m}^{(l)}
\in
\mathbb{R}^{n_{H,m}\times d_{\mathrm{ff}}},
\qquad
G_{L,m}^{(l)}
\in
\mathbb{R}^{n_{L,m}\times d_{\mathrm{ff}}},
\end{equation}
where \(n_{H,m}\) and \(n_{L,m}\) are their respective token lengths.

The corresponding positive activation frequencies are
\begin{equation}
p_{H,m,j}^{(l)}
=
\frac{1}{n_{H,m}}
\sum_{t=1}^{n_{H,m}}
\mathbf{1}\!\left(G_{H,m,t,j}^{(l)}>0\right),
\end{equation}
and
\begin{equation}
p_{L,m,j}^{(l)}
=
\frac{1}{n_{L,m}}
\sum_{t=1}^{n_{L,m}}
\mathbf{1}\!\left(G_{L,m,t,j}^{(l)}>0\right).
\end{equation}

Collecting the activation frequencies of all gate neurons at layer \(l\), we obtain the layer-wise activation signatures
\begin{equation}
\mathbf{p}_{H,m}^{(l)}
=
\left[
p_{H,m,1}^{(l)},
p_{H,m,2}^{(l)},
\ldots,
p_{H,m,d_{\mathrm{ff}}}^{(l)}
\right]
\in
\mathbb{R}^{d_{\mathrm{ff}}},
\end{equation}
and
\begin{equation}
\mathbf{p}_{L,m}^{(l)}
=
\left[
p_{L,m,1}^{(l)},
p_{L,m,2}^{(l)},
\ldots,
p_{L,m,d_{\mathrm{ff}}}^{(l)}
\right]
\in
\mathbb{R}^{d_{\mathrm{ff}}}.
\end{equation}

\textbf{Pairwise activation contrast.}
To quantify neuron-level differences within each aligned text pair, we define the pairwise activation gap at layer \(l\) as
\begin{equation}
\boldsymbol{\Delta}_{m}^{(l)}
=
\mathbf{p}_{H,m}^{(l)}
-
\mathbf{p}_{L,m}^{(l)}
\in
\mathbb{R}^{d_{\mathrm{ff}}},
\label{eq:pairwise_activation_gap}
\end{equation}
whose \(j\)-th component is
\begin{equation}
\Delta_{m,j}^{(l)}
=
p_{H,m,j}^{(l)}
-
p_{L,m,j}^{(l)}.
\end{equation}

Given an activation-gap threshold \(\tau>0\), neuron \((l,j)\) is considered sensitive for the \(m\)-th text pair if
\begin{equation}
\left|\Delta_{m,j}^{(l)}\right|\ge\tau.
\end{equation}
More specifically, it is considered human-sensitive for this pair when
\begin{equation}
\Delta_{m,j}^{(l)}\ge\tau,
\end{equation}
and LLM-sensitive when
\begin{equation}
\Delta_{m,j}^{(l)}\le-\tau.
\end{equation}

We encode the two sensitivity directions using the pairwise indicators
\begin{equation}
I_{m,l,j}^{H}
=
\mathbf{1}\!\left(\Delta_{m,j}^{(l)}\ge\tau\right),
\qquad
I_{m,l,j}^{L}
=
\mathbf{1}\!\left(\Delta_{m,j}^{(l)}\le-\tau\right).
\label{eq:pairwise_sensitivity_indicator}
\end{equation}

\textbf{Cross-pair consensus selection.}
A neuron that appears sensitive in only a small number of text pairs may reflect pair-specific content rather than a general Human/LLM distinction. We therefore aggregate the pairwise indicators over \(M\) human--LLM text pairs and compute the cross-pair support frequencies
\begin{equation}
f_{l,j}^{H}
=
\frac{1}{M}
\sum_{m=1}^{M}
I_{m,l,j}^{H},
\qquad
f_{l,j}^{L}
=
\frac{1}{M}
\sum_{m=1}^{M}
I_{m,l,j}^{L}.
\label{eq:cross_pair_support}
\end{equation}

These quantities characterize how consistently neuron \((l,j)\) exhibits a human- or LLM-oriented activation difference across different text pairs. Given a minimum support threshold \(\gamma\), neuron \((l,j)\) is selected as human-sensitive if
\begin{equation}
f_{l,j}^{H}\ge\gamma,
\end{equation}
and as LLM-sensitive if
\begin{equation}
f_{l,j}^{L}\ge\gamma.
\end{equation}

The consensus criterion filters out pair-specific activation variations and retains neurons whose class-conditional activation differences are consistently observed across the discovery corpus. The resulting sets of human-sensitive and LLM-sensitive neurons are defined as
\begin{equation}
\mathcal{S}_{H}
=
\left\{
(l,j)\mid f_{l,j}^{H}\ge\gamma
\right\},
\qquad
\mathcal{S}_{L}
=
\left\{
(l,j)\mid f_{l,j}^{L}\ge\gamma
\right\}.
\label{eq:sensitive_neuron_sets}
\end{equation}

The default settings of Neurons-Detect are
\(M=1{,}024\), \(\tau=0.15\), and \(\gamma=0.8\).


\subsection{Prototype-Based Neuron Detection Score}

After identifying the two sensitive-neuron sets, Neurons-Detect summarizes their class-conditional activation behavior using neuron-level prototypes. A test text is subsequently scored according to its relative deviation from the class-conditional activation prototypes defined over the two sensitive-neuron sets.

\textbf{Class-conditional activation prototypes.}
For each human-sensitive neuron \((l,j)\in\mathcal{S}_{H}\), we define its human activation prototype as
\begin{equation}
\bar{p}_{H,j}^{(l)}
=
\frac{
\sum_{m=1}^{M}
I_{m,l,j}^{H}
p_{H,m,j}^{(l)}
}{
\sum_{m=1}^{M}
I_{m,l,j}^{H}
}.
\label{eq:human_activation_prototype}
\end{equation}
Similarly, for each LLM-sensitive neuron \((l,j)\in\mathcal{S}_{L}\), its LLM activation prototype is defined as
\begin{equation}
\bar{p}_{L,j}^{(l)}
=
\frac{
\sum_{m=1}^{M}
I_{m,l,j}^{L}
p_{L,m,j}^{(l)}
}{
\sum_{m=1}^{M}
I_{m,l,j}^{L}
}.
\label{eq:llm_activation_prototype}
\end{equation}

Each prototype is therefore estimated only from the text pairs in which the corresponding neuron exhibits the expected sensitivity direction. This conditional aggregation reduces the influence of observations that do not exhibit the corresponding sensitivity direction, thereby preserving the characteristic activation behavior of the selected neuron.

\textbf{Prototype-distance scoring.}
For a test text \(x\), let \(p_{j}^{(l)}(x)\) denote its positive pre-activation frequency at neuron \((l,j)\). We define the normalized squared distance from \(x\) to the human-sensitive activation prototype as
\begin{equation}
D_{H}(x)
=
\frac{1}{|\mathcal{S}_{H}|}
\sum_{(l,j)\in\mathcal{S}_{H}}
\left(
p_{j}^{(l)}(x)
-
\bar{p}_{H,j}^{(l)}
\right)^{2},
\label{eq:human_prototype_distance}
\end{equation}
and the corresponding distance to the LLM-sensitive activation prototype as
\begin{equation}
D_{L}(x)
=
\frac{1}{|\mathcal{S}_{L}|}
\sum_{(l,j)\in\mathcal{S}_{L}}
\left(
p_{j}^{(l)}(x)
-
\bar{p}_{L,j}^{(l)}
\right)^{2}.
\label{eq:llm_prototype_distance}
\end{equation}

The normalization by the number of selected neurons controls for differences in the cardinalities of \(\mathcal{S}_{H}\) and \(\mathcal{S}_{L}\).

We then define the Neuron Detection Score (NDS) as the normalized prototype-distance ratio
\begin{equation}
\mathrm{NDS}(x)
=
\frac{D_{H}(x)}
{D_{L}(x)+\varepsilon},
\label{eq:neuron_detection_score}
\end{equation}
where \(\varepsilon\) is a small constant introduced for numerical stability. The NDS jointly reflects the deviation from the human-sensitive activation prototype and the proximity to the LLM-sensitive activation prototype. Accordingly, a larger NDS indicates stronger relative evidence that the test text is LLM-generated.

The final prediction is obtained by thresholding the NDS:
\begin{equation}
\mathcal{D}(x)
=
\begin{cases}
\text{LLM-generated text},
&
\mathrm{NDS}(x)>\delta,
\\
\text{Human-written text},
&
\mathrm{NDS}(x)\le\delta,
\end{cases}
\label{eq:final_detection_rule}
\end{equation}
where \(\delta\) is a predefined detection threshold.

\section{EXPERIMENTS}

In this section, we evaluate Neurons-Detect from two primary perspectives: overall detection effectiveness and robustness to proxy-model replacement. We further conduct a series of analyses to examine its robustness under paraphrasing and varying text lengths, the sensitivity of sensitive-neuron selection, the choice of FFN neuron positions, and cross-lingual transferability.

\subsection{Main Experiment}

\textbf{Datasets}.
We evaluate the detectors on three datasets adopted in the main experiments of DNA-DetectLLM~\cite{dnallm}: XSum~\cite{xsum} for news articles, WritingPrompts~\cite{writing} for creative writing, and ArXiv~\cite{arxiv} for academic writing. For each dataset, LLM-generated texts are produced by three source models: GPT-4 Turbo, Gemini-2.0 Flash, and Claude-3.7 Sonnet, resulting in nine domain--source-model evaluation settings.

For each setting, we retain only paired human-written and LLM-generated texts for which both texts contain more than 50 words. We then randomly sample 1,000 pairs from the eligible samples, yielding 1,000 human-written texts and 1,000 LLM-generated texts in each setting.

\begin{table*}[t]
\centering
\caption{AUROC (\%) of detectors on human-written vs.\ LLM-generated text across datasets and LLMs. GPT-4T: GPT-4 Turbo, Gemini: Gemini-2.0 Flash, Claude: Claude-3.7 Sonnet. Bold text indicates the maximum value in a column.}
\label{tab:detectors_auroc}
\small
\setlength{\tabcolsep}{4pt}
\begin{tabular}{lcccccccccc}
\toprule
\multirow{2}{*}{\textbf{Detector}} &
\multicolumn{3}{c}{\textbf{XSum}} &
\multicolumn{3}{c}{\textbf{WritingPrompts}} &
\multicolumn{3}{c}{\textbf{ArXiv}} &
\textbf{Avg.} \\
\cmidrule(lr){2-4}\cmidrule(lr){5-7}\cmidrule(lr){8-10}\cmidrule(lr){11-11}
& \textbf{GPT-4T} & \textbf{Gemini} & \textbf{Claude}
& \textbf{GPT-4T} & \textbf{Gemini} & \textbf{Claude}
& \textbf{GPT-4T} & \textbf{Gemini} & \textbf{Claude}
& \textbf{AUC} \\
\midrule
\rowcolor[gray]{0.95}
\multicolumn{11}{c}{\textbf{Training-based Methods}} \\
Roberta-base
& 61.64 & 67.19 & 64.40
& 50.41 & 57.21 & 56.90
& 50.71 & 52.40 & 69.54
& 58.93 \\
RADAR
& 94.53 & 95.68 & 95.52 & 92.49 & 91.53 & 92.38 & 95.60 & 68.18 & 36.55 
& 84.72 \\
\rowcolor[gray]{0.95}
\multicolumn{11}{c}{\textbf{Probability-based Methods}} \\
Likelihood
& 88.02 & 90.54 & 89.73
& 91.78 & 98.67 & 90.64
& 73.53 & 99.58 & 99.22
& 91.30 \\
Fast-DetectGPT
& 67.78 & 90.83 & 86.37
& 56.02 & 90.56 & 79.88
& 95.05 & 99.18 & 96.38
& 84.67 \\
Binoculars
& 68.51 & 90.75 & 73.33
& 43.97 & 93.23 & 52.04
& 90.16 & 99.17 & 96.75
& 78.66 \\
Lastde
& 55.80 & 57.55 & 52.32
& 45.04 & 45.38 & 32.34
& 87.31 & 94.74 & 89.10
& 62.18 \\
Lastde++
& 65.11 & 86.91 & 81.79
& 49.59 & 78.08 & 69.05
& 92.11 & 97.26 & 89.34
& 78.80 \\
DNA-DetectLLM
& 70.48 & 91.48 & 76.46
& 43.95 & 93.66 & 55.51
& 88.78 & 99.28 & 97.29
& 79.65 \\
\rowcolor[gray]{0.95}
\multicolumn{11}{c}{\textbf{Feature-based Methods}} \\
TextFluoroscopy
& 99.95 & 99.29 & 99.89
& 99.38 & 96.84 & 98.43
& 99.61 & 99.87 & 98.40
& 99.07 \\
RepreGuard
& 96.56 & 92.49 & 90.65
& 94.73 & 89.44 & 86.07
& 99.33 & 98.73 & 97.51
& 93.95 \\
Neurons-Detect
& \textbf{99.97} & \textbf{99.82} & \textbf{99.99}
& \textbf{99.87} & \textbf{99.69} & \textbf{99.77}
& \textbf{99.93} & \textbf{100.00} & \textbf{100.00}
& \textbf{99.89} \\
\bottomrule
\end{tabular}
\end{table*}

\textbf{Baselines \& metric}. We compare Neurons-Detect with ten representative baselines from three methodological categories. The training-based baselines include RoBERTa-base~\cite{openai_roberta_detector} and RADAR~\cite{radar}. The probability-based baselines include Likelihood, Fast-DetectGPT~\cite{fastdetectgpt}, Binoculars~\cite{binoculars}, Lastde, Lastde++~\cite{lastde}, and DNA-DetectLLM~\cite{dnallm}. The feature-based baselines include TextFluoroscopy~\cite{TextFluoroscopy} and RepreGuard~\cite{repreguard}. We use the area under the receiver operating characteristic curve (AUROC) as the primary evaluation metric~\cite{b36}.

\textbf{Implementation details}. For controlled comparison, all methods requiring a single proxy LLM use Qwen3-4B, whereas methods requiring two proxy LLMs use Qwen3-4B together with Qwen3-4B-Instruct-2507. Both models belong to the Qwen3 family~\cite{qwen3}, and are loaded in FP16 precision.

For feature-based methods involving a probing stage, including TextFluoroscopy and RepreGuard, we use the same 1,024 paired human--LLM texts used for sensitive-neuron discovery in Neurons-Detect, thereby matching the amount of labeled calibration data across these methods. The evaluation samples are disjoint from the 1,024 calibration pairs, preventing overlap between calibration/probe fitting and evaluation.

\textbf{Results}.
Table~\ref{tab:detectors_auroc} reports the AUROC results across the nine domain--source-model evaluation settings. Neurons-Detect achieves the highest AUROC in all nine settings, with an average AUROC of 99.89\%, outperforming the strongest baseline, TextFluoroscopy, by 0.82 percentage points. These results demonstrate that Neurons-Detect maintains consistently strong detection performance across diverse writing domains and source LLMs.

The training-based and probability-based baselines exhibit substantially larger performance variation across the evaluated settings. RoBERTa-base achieves an average AUROC of 58.93\%, while RADAR reaches 84.72\% but shows marked degradation in several ArXiv settings. Among the probability-based methods, Likelihood achieves the strongest average performance at 91.30\%, whereas the remaining methods show pronounced variations across domains and source LLMs, particularly on WritingPrompts. These results indicate that the effectiveness of these detection signals varies considerably across evaluation conditions.

Feature-based methods achieve substantially stronger overall performance than the training-based and probability-based baselines, indicating that internal representations provide highly discriminative signals for LLM-generated text detection. In particular, TextFluoroscopy achieves an average AUROC of 99.07\%. Nevertheless, Neurons-Detect consistently outperforms both feature-based baselines across all nine domain--source-model settings, reaching an average AUROC of 99.89\%. This consistent advantage supports the effectiveness of localizing discriminative evidence at the neuron level rather than relying on coarse layer-level representations.

\subsection{Proxy-Robust Experiment}

\begin{table*}[t]
\centering
\caption{AUROC (\%) of different detectors across proxy models on the processed RealDet benchmark. Avg. denotes the average AUROC across all proxy models, and Gap denotes the maximum performance gap. Model abbreviations: Q3 = Qwen3-4B, L3 = Llama-3.1-8B, Mis = Mistral-7B, ILM = InternLM2-7B, Q2.5 = Qwen2.5-7B, Yi = Yi-6B, Fal = Falcon3-7B-Instruct, G2-2 = Gemma2-2B-it, G2-9 = Gemma2-9B-it, G3-1 = Gemma3-1B-it.}
\label{tab:detector_auroc_across_models}
\renewcommand{\arraystretch}{1.35}
\setlength{\tabcolsep}{3.0pt}
\small
\begin{tabular*}{\textwidth}{@{\extracolsep{\fill}}lcccccccccccc}
\toprule
\textbf{Detector}
& \textbf{Q3}
& \textbf{L3}
& \textbf{Mis}
& \textbf{ILM}
& \textbf{Q2.5}
& \textbf{Yi}
& \textbf{Fal}
& \textbf{G2-2}
& \textbf{G2-9}
& \textbf{G3-1}
& \textbf{Avg.}
& \textbf{Gap} \\
\midrule
\rowcolor[gray]{0.95}
\multicolumn{13}{c}{\textbf{Probability-based Methods}} \\
Likelihood      & 93.96 & 90.43 & 91.04 & 91.42 & 92.13 & 90.74 & 91.93 & 94.10 & 90.33 & 94.10 & 92.02 & 3.77 \\
Fast-DetectGPT  & 83.33 & 90.42 & 94.37 & 61.92 & 72.22 & 89.76 & 72.18 & 96.08 & 95.80 & 72.86 & 82.89 & 34.16 \\
Lastde          & 78.35 & 89.86 & 89.93 & 85.16 & 89.34 & 89.04 & 72.40 & 93.30 & 65.96 & 69.75 & 82.31 & 27.34 \\
Lastde++        & 76.46 & 89.61 & 93.87 & 62.69 & 70.77 & 88.30 & 68.94 & 97.24 & 96.73 & 66.29 & 81.09 & 34.55 \\
Binoculars      & 85.39 & 92.65 & 95.02 & 63.11 & 72.81 & 91.69 & 64.27 & 96.10 & 95.52 & 76.86 & 83.34 & 32.99 \\
DNA-DetectLLM   & 85.66 & 90.98 & 96.58 & 57.49 & 71.53 & 97.24 & 62.68 & 96.14 & 96.98 & 70.57 & 82.59 & 39.75 \\
\rowcolor[gray]{0.95}
\multicolumn{13}{c}{\textbf{Feature-based Methods}} \\
TextFluoroscopy & 97.88 & 89.54 & 90.31 & 98.17 & 99.13 & 99.30 & 99.45 & 87.13 & 97.85 & 79.96 & 93.87 & 19.49 \\
RepreGuard & 92.59 & 97.22 & 95.34 & 97.50 & 95.41 & 97.82 & 97.19 & 94.29 & 97.86 & 75.83 & 94.10 & 22.03 \\
\textbf{Neurons-Detect}
& \textbf{99.42} & \textbf{99.27} & \textbf{99.42} & \textbf{99.18} & \textbf{99.69}
& \textbf{99.47} & \textbf{99.77} & \textbf{99.00} & \textbf{99.35} & \textbf{98.65}
& \textbf{99.32} & \textbf{1.12} \\
\bottomrule
\end{tabular*}
\end{table*}

\begin{figure*}[t]
    \centering
    \includegraphics[width=0.85\linewidth]{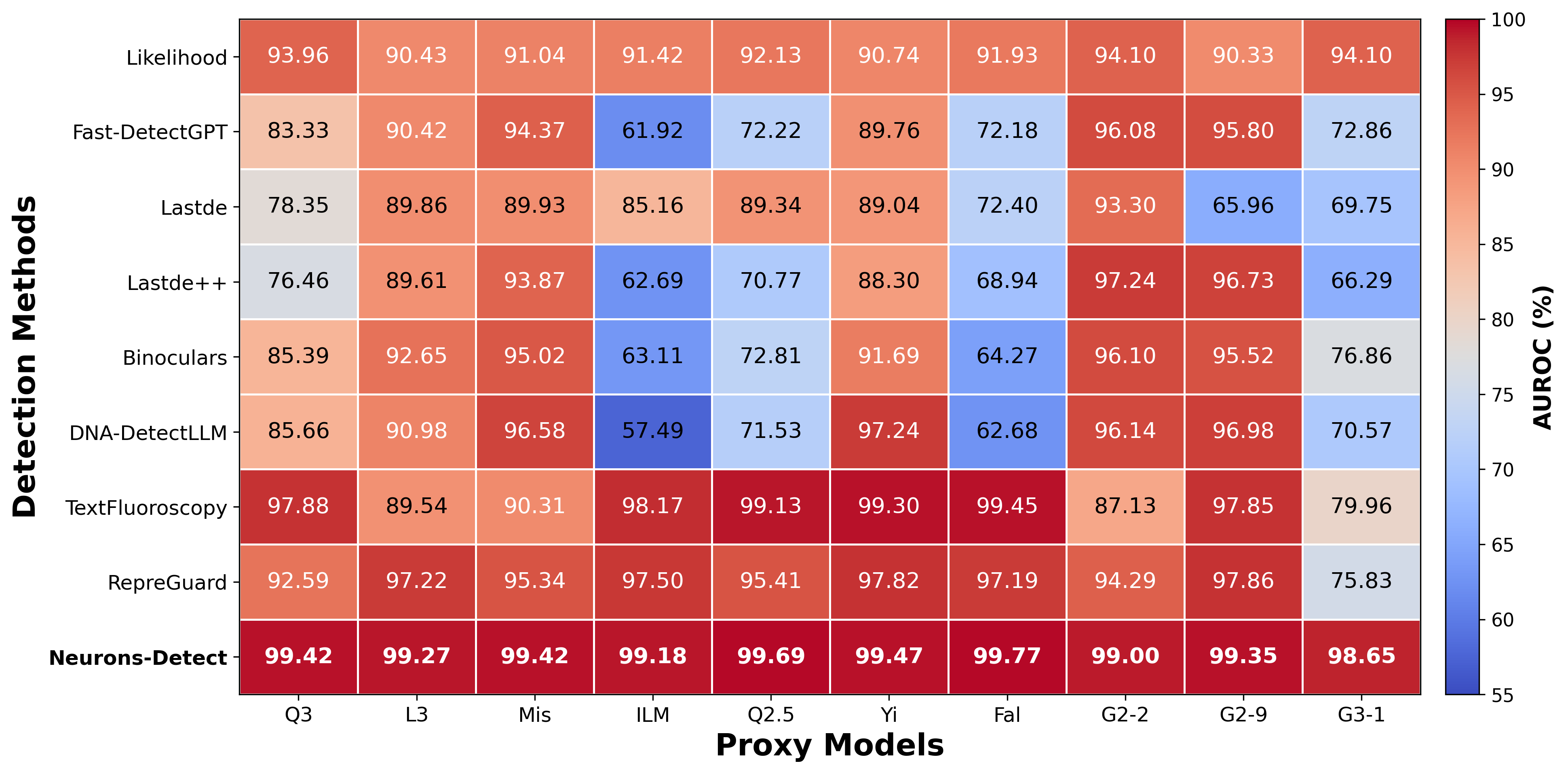}
    \caption{Heatmap visualization of the AUROC (\%) matrix in Table~\ref{tab:detector_auroc_across_models}. Warmer colors indicate higher values.}
    \label{fig:proxy_heatmap}
\end{figure*}

\begin{figure}[t]
    \centering
    \includegraphics[width=0.85\linewidth]{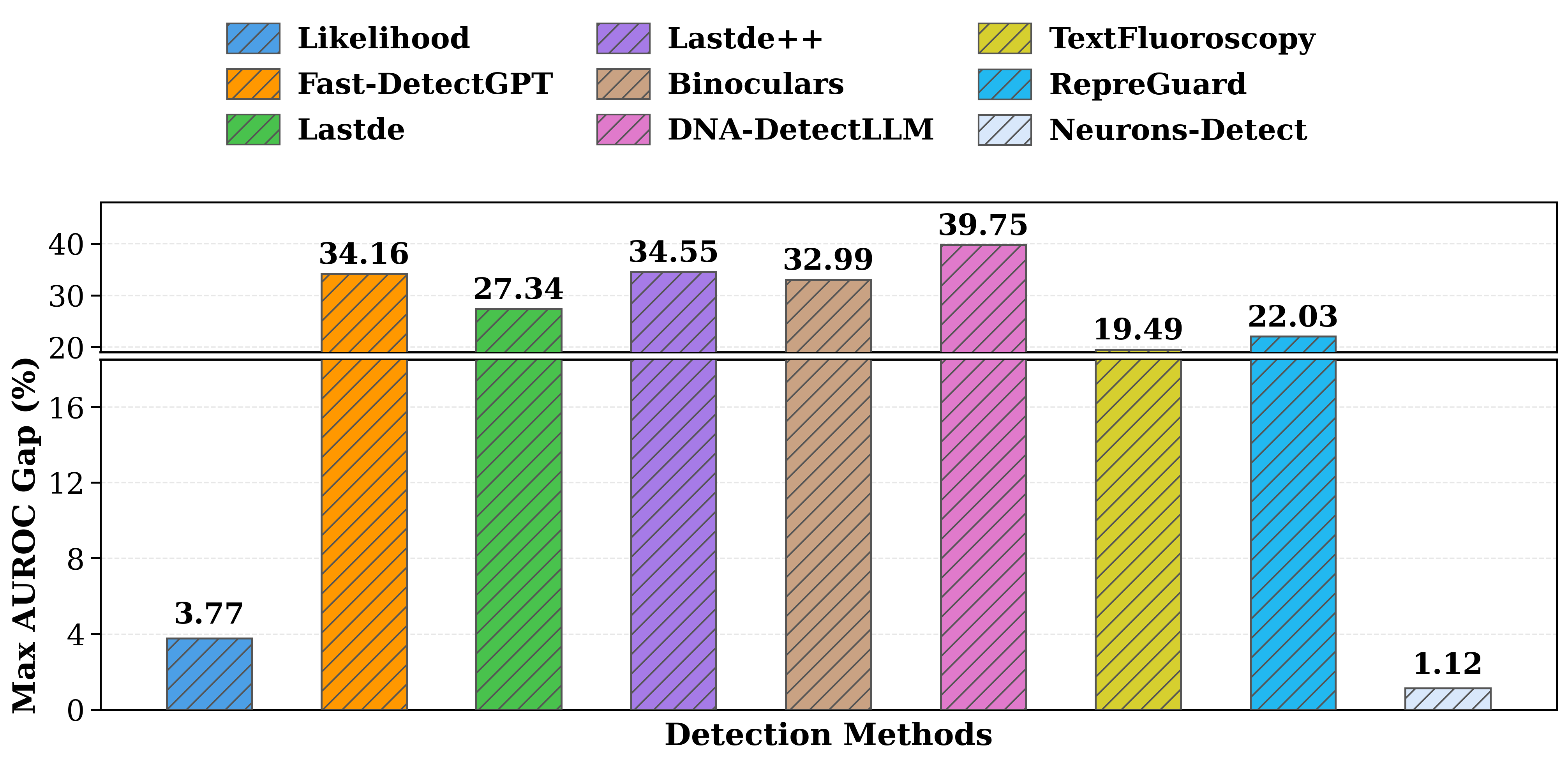}
    \caption{Maximum AUROC gap of different detectors across proxy models on the processed RealDet benchmark. A smaller gap indicates reduced performance fluctuation under proxy-model replacement. Neurons-Detect achieves the lowest gap among all compared methods.}
    \label{fig:proxy_gap}
\end{figure}

We next evaluate the robustness of different detectors to proxy-model replacement. To isolate the effect of proxy-model choice, we use a fixed evaluation set from the processed RealDet benchmark~\cite{RealDet}, containing 500 randomly selected human--LLM text pairs, and vary only the proxy-model configuration. We compare Neurons-Detect with eight representative proxy-model-based baselines, including six probability-based methods and two feature-based methods. AUROC is used as the evaluation metric, consistent with the main experiment.

We evaluate the methods under ten representative proxy-model configurations, covering Qwen3-4B~\cite{qwen3}, Llama-3.1-8B~\cite{llama}, Mistral-7B-v0.1~\cite{mistral}, InternLM2-7B~\cite{internlm}, Qwen2.5-7B~\cite{qwen2p5}, Yi-6B~\cite{yi}, Falcon3-7B-Instruct~\cite{falcon3}, Gemma-2-2B-it, Gemma-2-9B-it~\cite{gemma2}, and Gemma-3-1B-it~\cite{gemma3}. For methods requiring two proxy models, we use a matched model from the same model family, preferring an instruction-tuned or chat variant when available. The complete model-pair configurations are provided in the supplementary material. All proxy models are loaded in FP16 precision.

Table~\ref{tab:detector_auroc_across_models} reports the AUROC results across the ten proxy-model configurations. Most probability-based methods exhibit substantial performance variation under proxy-model replacement. Fast-DetectGPT, Lastde, Lastde++, Binoculars, and DNA-DetectLLM show AUROC gaps of 34.16, 27.34, 34.55, 32.99, and 39.75 percentage points, respectively. Likelihood is comparatively more stable, with a gap of 3.77 percentage points, but its average AUROC remains substantially lower than that of Neurons-Detect. These results show that the performance of most probability-based detectors is strongly affected by the choice of proxy model.

Feature-based methods achieve stronger average performance than most probability-based baselines, but still exhibit considerable variation across proxy models. TextFluoroscopy achieves an average AUROC of 93.87\% with a gap of 19.49 percentage points, while RepreGuard reaches an average AUROC of 94.10\% with a gap of 22.03 percentage points. These results indicate that although layer-level representations provide effective detection signals, their performance remains sensitive to proxy-model replacement.

In contrast, Neurons-Detect achieves an average AUROC of 99.32\%, the highest among all evaluated methods, while maintaining a maximum AUROC gap of only 1.12 percentage points, the smallest across all methods. Moreover, its AUROC remains above 98.65\% for all ten proxy models. These results demonstrate that Neurons-Detect simultaneously maintains high detection effectiveness and low performance variation under proxy-model replacement.

Fig.~\ref{fig:proxy_heatmap} visualizes the AUROC matrix across proxy models, while Fig.~\ref{fig:proxy_gap} summarizes the corresponding maximum AUROC gaps. The baseline methods exhibit visibly larger cross-proxy variation, whereas Neurons-Detect maintains consistently high AUROC values and the smallest performance gap. These visualizations further illustrate the stability of Neurons-Detect under proxy-model replacement.

\subsection{Robustness under LLM Rewriting}

We evaluate the robustness of different detectors under LLM rewriting using the rewrite subset released by ImBD~\cite{imbd}. The rewrite subset contains texts rewritten by LLMs while preserving the original content. For each dataset, we report the average AUROC over five rewriting models. Detailed dataset and model configurations are provided in the supplementary material.

As shown in Table~\ref{tab:rewrite_robustness_avg}, probability-based methods exhibit substantially lower performance under LLM rewriting, with average AUROC scores mostly ranging from 60\% to 70\%. Feature-based methods perform considerably better, with TextFluoroscopy achieving an average AUROC of 96.71\%. Neurons-Detect achieves the highest average AUROC of 97.27\%, indicating that the proposed neuron-level detection evidence remains effective under LLM rewriting.

\begin{table}[t]
\centering
\caption{Robustness under LLM rewriting. AUROC (\%) is averaged over five rewriting models for each dataset. Avg. denotes the average AUROC across XSum, Writing, and SQuAD. The best and second-best results are highlighted in bold and underlined, respectively.}
\label{tab:rewrite_robustness_avg}
\renewcommand{\arraystretch}{1.15}
\setlength{\tabcolsep}{5.5pt}
\small
\begin{tabular}{lcccc}
\toprule
\textbf{Detector} 
& \textbf{XSum} 
& \textbf{Writing} 
& \textbf{SQuAD} 
& \textbf{Avg.} \\
\midrule
\rowcolor[gray]{0.95}
\multicolumn{5}{c}{\textbf{Probability-based Methods}} \\
Likelihood      & 62.70 & 76.74 & 66.92 & 68.79 \\
Fast-DetectGPT  & 73.59 & 67.23 & 69.45 & 70.09 \\
Lastde          & 60.50 & 54.99 & 65.52 & 60.34 \\
Lastde++        & 75.24 & 61.58 & 69.31 & 68.71 \\
Binoculars      & 71.77 & 65.58 & 64.87 & 67.41 \\
DNA-DetectLLM   & 74.69 & 65.72 & 67.95 & 69.45 \\
\rowcolor[gray]{0.95}
\multicolumn{5}{c}{\textbf{Feature-based Methods}} \\
TextFluoroscopy & \underline{98.32} & \underline{96.38} & \textbf{95.44} & \underline{96.71} \\
RepreGuard      & 86.01 & 83.57 & 74.73 & 81.44 \\
\textbf{Neurons-Detect}
                & \textbf{98.81} & \textbf{97.59} & \underline{95.41} & \textbf{97.27} \\
\bottomrule
\end{tabular}
\end{table}

\subsection{Robustness across Different Text Lengths}

We evaluate detection performance across different input lengths on the processed RealDet benchmark~\cite{RealDet}, which contains 500 human--LLM text pairs. Each test sample is truncated to 40, 80, 120, 160, 200, and 240 tokens. We compare Neurons-Detect with five representative baselines and use AUROC as the evaluation metric. Gemma-2-9B-it is used for single-proxy methods, while Gemma-2-9B and Gemma-2-9B-it are used for methods requiring two proxy models.

\begin{figure}[t]
    \centering
    \includegraphics[width=0.85\linewidth]{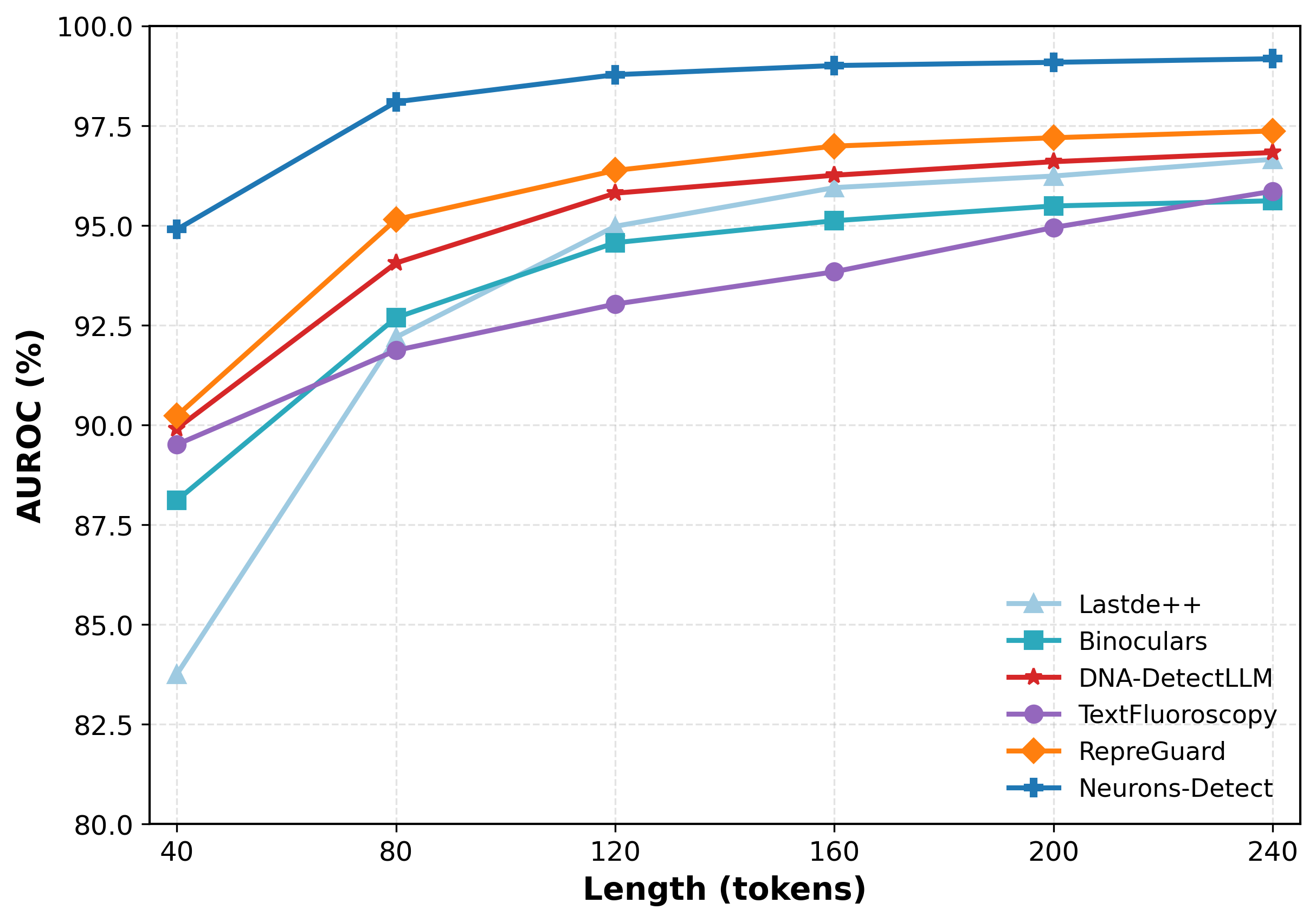}
    \caption{AUROC (\%) of different detectors on the processed RealDet benchmark under different lengths.}
    \label{fig:length_impact}
\end{figure}

As shown in Fig.~\ref{fig:length_impact}, the performance of most methods improves as the input length increases. Neurons-Detect consistently achieves the highest AUROC across all evaluated token budgets. Notably, it reaches 94.90\% AUROC with only 40 tokens and 99.18\% with 240 tokens, indicating that Neurons-Detect remains effective even when only limited textual context is available.

\subsection{Hyperparameter Sensitivity}

\begin{figure*}[t]
    \centering
    \includegraphics[width=0.85\linewidth]{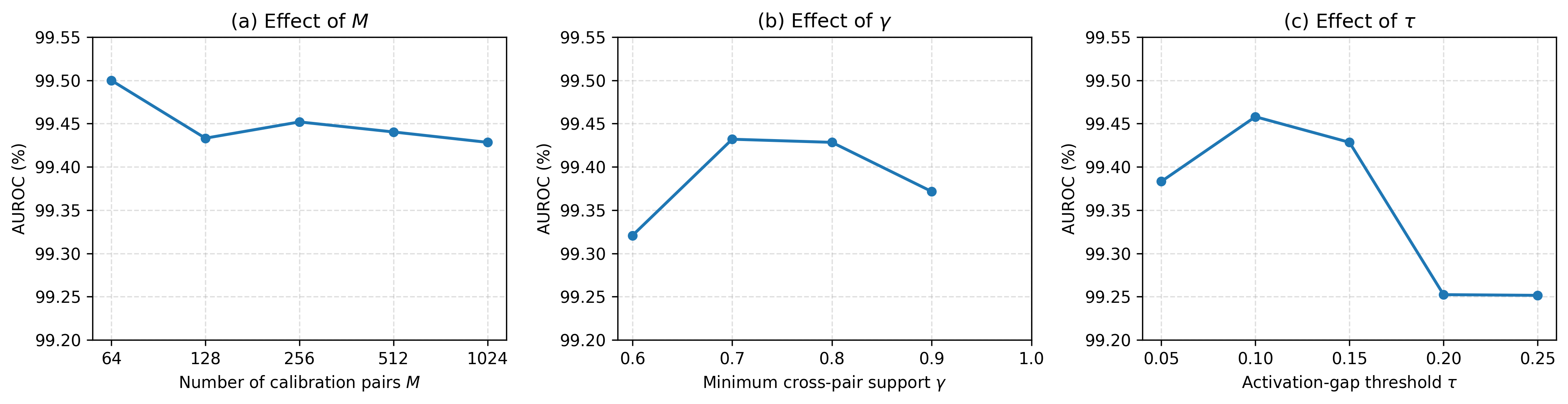}
    \caption{Sensitivity analysis of the hyperparameters used for sensitive-neuron selection.
We vary one hyperparameter at a time and report AUROC on RealDet.
(a) Effect of the number of calibration pairs \(M\) with \(\gamma=0.8\) and \(\tau=0.15\).
(b) Effect of the minimum cross-pair support threshold \(\gamma\) with \(M=1024\) and \(\tau=0.15\).
(c) Effect of the activation-gap threshold \(\tau\) with \(M=1024\) and \(\gamma=0.8\).}
    \label{fig:ablation_nft}
\end{figure*}

We analyze the sensitivity of Neurons-Detect to three hyperparameters involved in sensitive-neuron selection: the number of calibration pairs \(M\), the minimum cross-pair support threshold \(\gamma\), and the activation-gap threshold \(\tau\). In each analysis, one hyperparameter is varied while the others are fixed at their default values, \(M=1024\), \(\gamma=0.8\), and \(\tau=0.15\).

As shown in Fig.~\ref{fig:ablation_nft}, Neurons-Detect remains stable across a broad range of settings. With only 64 calibration pairs, the method already achieves an AUROC of 99.50\%, and further increasing \(M\) yields only marginal improvement. When \(\gamma\) varies from 0.6 to 0.9, the AUROC remains consistently high, whereas \(\gamma=1.0\) results in no neuron being selected. Similarly, the AUROC remains above 99.25\% when \(\tau\) varies from 0.05 to 0.25, indicating limited sensitivity to the activation-gap threshold. Overall, Neurons-Detect is relatively insensitive to the exact hyperparameter choices within the evaluated ranges.

\subsection{Analysis of FFN Neuron Positions}

Following the FFN computation in Eq.~\ref{eq:ffn_computation}, we further examine the detection performance of neuron-level features extracted from different FFN positions. For the $l$-th layer, the FFN output is computed as:
\begin{equation}
\mathrm{FFN}^{(l)}(X^{(l)})=
\left(
\phi(X^{(l)}W_{\mathrm{gate}}^{(l)})
\odot
X^{(l)}W_{\mathrm{up}}^{(l)}
\right)
W_{\mathrm{down}}^{(l)} ,
\end{equation}
where $X^{(l)}$ denotes the input hidden states of layer $l$, $\phi(\cdot)$ is the activation function, and $\odot$ denotes element-wise multiplication. Based on this computation, we consider three additional neuron-related positions within the FFN: \textbf{Up projection}, \textbf{Gated intermediate}, and \textbf{FFN output}.

\textbf{Up projection.}
The up-projection branch is defined as:
\begin{equation}
U^{(l)} = X^{(l)}W_{\mathrm{up}}^{(l)} .
\end{equation}
This representation lies in the FFN intermediate space before gate modulation. For each unit $j$, we compute its response strength by averaging the absolute activation over tokens:
\begin{equation}
s^{\mathrm{up}}_{l,j}(x)=
\frac{1}{T}\sum_{t=1}^{T}|U^{(l)}_{t,j}| .
\end{equation}

\textbf{Gated intermediate.}
The gated intermediate representation is obtained after the gate branch modulates the up-projection branch:
\begin{equation}
I^{(l)} =
\phi\!\left(X^{(l)}W_{\mathrm{gate}}^{(l)}\right)
\odot
X^{(l)}W_{\mathrm{up}}^{(l)} .
\end{equation}
This representation corresponds to the FFN intermediate activation that directly enters the down projection. Its unit-level response strength is computed as:
\begin{equation}
s^{\mathrm{gated}}_{l,j}(x)=
\frac{1}{T}\sum_{t=1}^{T}|I^{(l)}_{t,j}| .
\end{equation}

\textbf{FFN output.}
The FFN output is produced by projecting the gated intermediate representation back to the hidden space:
\begin{equation}
O^{(l)} =
I^{(l)}W_{\mathrm{down}}^{(l)} .
\end{equation}
Its response strength is computed as:
\begin{equation}
s^{\mathrm{out}}_{l,j}(x)=
\frac{1}{T}\sum_{t=1}^{T}|O^{(l)}_{t,j}| .
\end{equation}

For each position, we select the Top-100 units within each layer using the same 1,024 human--LLM text pairs used for calibration in Neurons-Detect. All evaluation datasets are disjoint from this calibration set. Given a human-written text $x_i^{H}$ and its paired LLM-generated text $x_i^{L}$, the activation-strength difference of unit $(l,j)$ is defined as:
\begin{equation}
\Delta_{i,l,j}
=
s_{l,j}(x_i^{L})-s_{l,j}(x_i^{H}) .
\end{equation}
We then average this difference over all calibration pairs:
\begin{equation}
\overline{\Delta}_{l,j}
=
\frac{1}{M}\sum_{i=1}^{M}\Delta_{i,l,j},
\end{equation}
where $M=1024$ is the number of human--LLM text pairs. Within each layer, units with the largest $|\overline{\Delta}_{l,j}|$ are selected. Human and LLM reference vectors are then constructed from the selected-unit responses:
\begin{equation}
\mu_H=\frac{1}{M}\sum_{i=1}^{M} f(x_i^{H}),
\qquad
\mu_L=\frac{1}{M}\sum_{i=1}^{M} f(x_i^{L}),
\end{equation}
where $f(x)$ denotes the vector of response strengths of the selected units at the corresponding FFN position.

For a test text $x$, the detection score is computed as:
\begin{equation}
\mathrm{score}(x)=
\frac{\mathrm{MSE}(f(x),\mu_H)}
{\mathrm{MSE}(f(x),\mu_L)} .
\end{equation}
A larger score indicates that the text is relatively closer to the LLM reference than to the human reference. All features are extracted from Qwen3-4B.

\begin{table}[t]
\centering
\caption{
Comparison of different FFN neuron positions. XSum-GPT4T: XSum texts generated by GPT-4-Turbo; RealDet-500: 500 paired human/LLM texts from RealDet; SQuAD-RW-Llama3: paraphrased SQuAD texts generated from Llama-3-8B outputs.
}
\label{tab:ffn_neuron_position_analysis}
\normalsize
\setlength{\tabcolsep}{5pt}
\renewcommand{\arraystretch}{1.15}
\begin{tabular}{@{}lccc@{}}
\toprule
\textbf{\shortstack{FFN Neuron\\Position}}
& \textbf{\shortstack{XSum\\GPT4T}}
& \textbf{\shortstack{RealDet-\\500}}
& \textbf{\shortstack{SQuAD-RW\\Llama3}} \\
\midrule
Default (Gate pre-act.)
& \textbf{99.97}
& \textbf{99.42}
& \textbf{98.40} \\
Up projection
& 99.61
& 97.87
& 92.84 \\
Gated intermediate
& 71.31
& 86.65
& 56.64 \\
FFN output
& 45.60
& 80.23
& 55.35 \\
\bottomrule
\end{tabular}
\end{table}

\begin{figure}[t]
    \centering
    \includegraphics[width=0.8\linewidth]{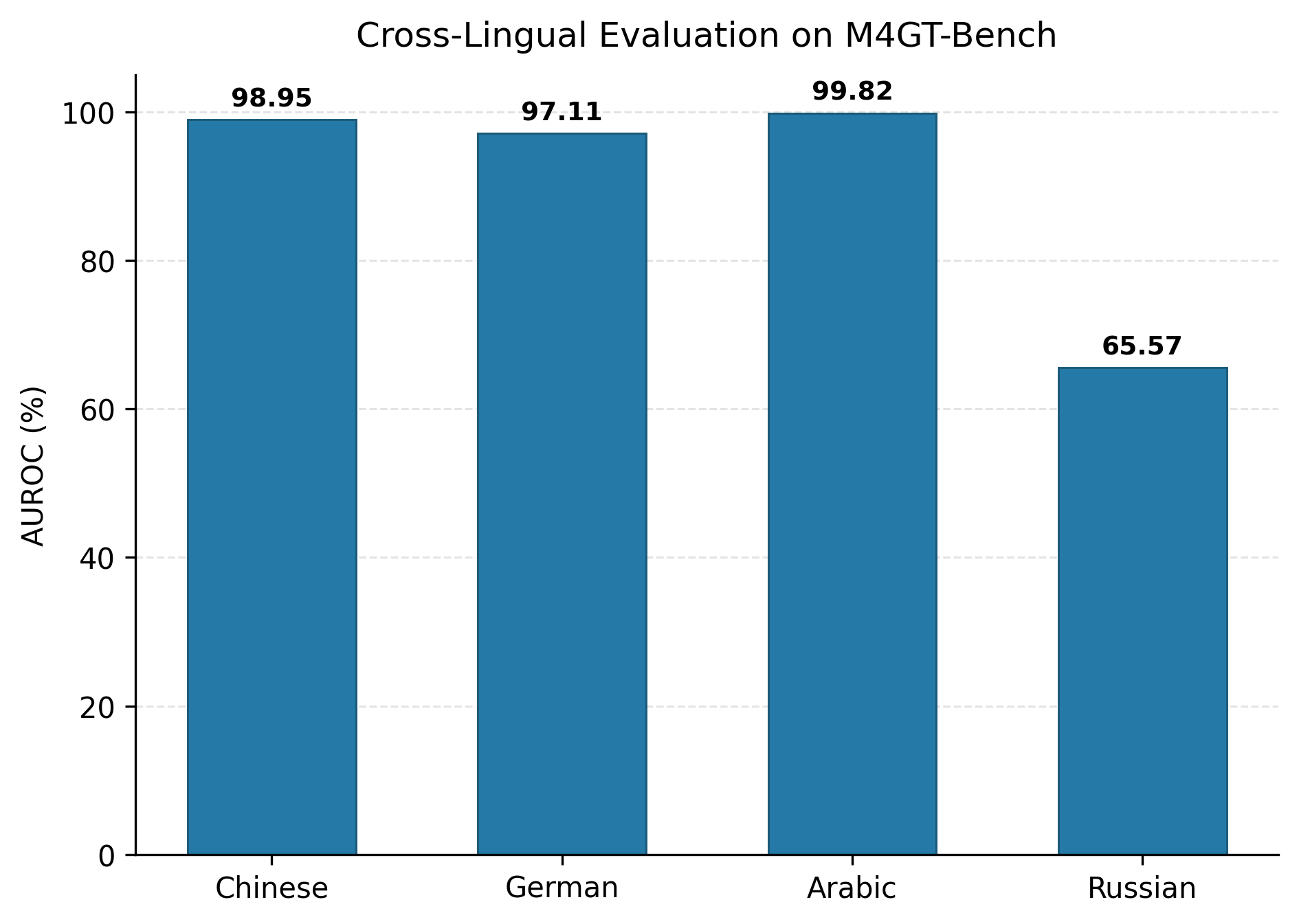}
    \caption{Cross-lingual performance of Neurons-Detect on M4GT-Bench.}
    \label{fig:cross_lingual_auroc}
\end{figure}

As shown in Table~\ref{tab:ffn_neuron_position_analysis}, the default gate pre-activation position used by Neurons-Detect achieves consistently strong performance across all three evaluation settings. The \textbf{Up projection} also provides effective detection signals, reaching AUROC scores of 99.61\%, 97.87\%, and 92.84\% on XSum-GPT4T, RealDet-500, and SQuAD-RW-Llama3, respectively.

Under the evaluated extraction and scoring schemes, the \textbf{Gated intermediate} and \textbf{FFN output} yield substantially lower performance than the gate pre-activation and up-projection positions. Overall, under the evaluated extraction and scoring schemes, the gate pre-activation achieves the strongest performance among the considered FFN representation positions, while the up-projection space also retains substantial discriminative information.

\subsection{Cross-Lingual Evaluation}

We examine whether the neuron-level detection evidence mined from English texts transfers to non-English scenarios. We evaluate Neurons-Detect on non-English subsets of M4GT-Bench~\cite{m4gtbench}, including Chinese, German, Arabic, and Russian. Each language contains 500 human-written texts and 500 LLM-generated texts. AUROC is used as the evaluation metric.

We use Qwen3-4B as the proxy model in FP16 precision. No language-specific neuron mining is performed; instead, the sensitive neurons identified from English human--LLM text pairs are directly applied to the non-English evaluation sets. This setting evaluates the cross-lingual transferability of the identified neuron-level evidence.

As shown in Fig.~\ref{fig:cross_lingual_auroc}, Neurons-Detect achieves AUROC scores of 98.95\%, 97.11\%, and 99.82\% on Chinese, German, and Arabic, respectively, indicating that the sensitive-neuron evidence identified from English calibration data transfers effectively to these languages. In contrast, the AUROC decreases to 65.57\% on Russian, suggesting that cross-lingual transfer is not uniform across languages.

\section{CONCLUSION} In this paper, we propose Neurons-Detect, a neuron-level method for LLM-generated text detection. By using a small number of human--LLM text pairs, Neurons-Detect identifies human-sensitive and LLM-sensitive neurons inside LLMs and performs detection based on their activation patterns. We show that such sensitive neurons widely exist in LLMs with gated FFN structures, providing compact and discriminative evidence for distinguishing human-written and LLM-generated texts. Experiments demonstrate that Neurons-Detect achieves strong detection performance and exhibits better robustness under proxy-model replacement and short-text settings compared with probability-based and feature-based methods. 


%



\ifCLASSOPTIONcaptionsoff
  \newpage
\fi

\bibliographystyle{IEEEtran}
\bibliography{references_ieee_verified}

@IEEEtranBSTCTL{IEEEexample:BSTcontrol,
  CTLuse_forced_etal       = "yes",
  CTLmax_names_forced_etal = "6",
  CTLnames_show_etal       = "1"
}

@article{b1,
  author  = {{OpenAI} and others},
  title   = {{GPT-4} Technical Report},
  journal = {arXiv preprint arXiv:2303.08774},
  year    = {2023},
  doi     = {10.48550/arXiv.2303.08774}
}

@article{b2,
  author  = {Touvron, Hugo and Lavril, Thibaut and Izacard, Gautier and Martinet, Xavier and Lachaux, Marie-Anne and Lacroix, Timoth{\'e}e and Rozi{\`e}re, Baptiste and Goyal, Naman and Hambro, Eric and Azhar, Faisal and Rodriguez, Aurelien and Joulin, Armand and Grave, Edouard and Lample, Guillaume},
  title   = {{LLaMA}: Open and Efficient Foundation Language Models},
  journal = {arXiv preprint arXiv:2302.13971},
  year    = {2023},
  doi     = {10.48550/arXiv.2302.13971}
}

@article{b3,
  author  = {Bai, Jinze and others},
  title   = {{Qwen} Technical Report},
  journal = {arXiv preprint arXiv:2309.16609},
  year    = {2023},
  doi     = {10.48550/arXiv.2309.16609}
}

@article{kobak2025llmwriting,
  author  = {Kobak, Dmitry and Gonz{\'a}lez-M{\'a}rquez, Rita and Horv{\'a}t, Em\H{o}ke-{\'A}gnes and Lause, Jan},
  title   = {Delving into {LLM}-assisted writing in biomedical publications through excess vocabulary},
  journal = {Science Advances},
  volume  = {11},
  number  = {27},
  month   = jul,
  year    = {2025},
  note    = {Art. no. eadt3813},
  doi     = {10.1126/sciadv.adt3813}
}

@article{bai2025llmpersuasion,
  author  = {Bai, Hui and Voelkel, Jan G. and Muldowney, Shane and Eichstaedt, Johannes C. and Willer, Robb},
  title   = {{LLM}-Generated Messages Can Persuade Humans on Policy Issues},
  journal = {Nature Communications},
  volume  = {16},
  year    = {2025},
  note    = {Art. no. 6037},
  doi     = {10.1038/s41467-025-61345-5}
}

@inproceedings{fang2025secretly,
  author    = {Fang, Hao and Kong, Jiawei and Zhuang, Tianqu and Qiu, Yixiang and Gao, Kuofeng and Chen, Bin and Xia, Shu-Tao and Wang, Yaowei and Zhang, Min},
  title     = {Your Language Model Can Secretly Write Like Humans: Contrastive Paraphrase Attacks on {LLM}-Generated Text Detectors},
  booktitle = {Proceedings of the 2025 Conference on Empirical Methods in Natural Language Processing},
  address   = {Suzhou, China},
  publisher = {Association for Computational Linguistics},
  pages     = {8585--8602},
  month     = nov,
  year      = {2025},
  doi       = {10.18653/v1/2025.emnlp-main.433}
}

@article{ma2026misinformation,
  author  = {Ma, Yulong and Zhang, Xinsheng and Ren, Jinge and Wang, Runzhou and Wang, Minghu and Chen, Yang},
  title   = {Linguistic Features of {AI} Mis/Disinformation and the Detection Limits of {LLMs}},
  journal = {Nature Communications},
  volume  = {17},
  year    = {2026},
  note    = {Art. no. 456},
  doi     = {10.1038/s41467-025-67145-1}
}

@article{dathathri2024synthid,
  author  = {Dathathri, Sumanth and others},
  title   = {Scalable Watermarking for Identifying Large Language Model Outputs},
  journal = {Nature},
  volume  = {634},
  pages   = {818--823},
  year    = {2024},
  doi     = {10.1038/s41586-024-08025-4}
}

@inproceedings{liang2025watermark,
  author    = {Liang, Jiacheng and Wang, Zian and Hong, Spencer and Ji, Shouling and Wang, Ting},
  title     = {Watermark under Fire: A Robustness Evaluation of {LLM} Watermarking},
  booktitle = {Findings of the Association for Computational Linguistics: EMNLP 2025},
  address   = {Suzhou, China},
  publisher = {Association for Computational Linguistics},
  pages     = {21050--21074},
  month     = nov,
  year      = {2025},
  doi       = {10.18653/v1/2025.findings-emnlp.1148}
}

@article{wu2025survey,
  author  = {Wu, Junchao and Yang, Shu and Zhan, Runzhe and Yuan, Yulin and Chao, Lidia Sam and Wong, Derek Fai},
  title   = {A Survey on {LLM}-Generated Text Detection: Necessity, Methods, and Future Directions},
  journal = {Computational Linguistics},
  volume  = {51},
  number  = {1},
  pages   = {275--338},
  year    = {2025},
  doi     = {10.1162/coli_a_00549}
}

@article{b4,
  author  = {Guo, Biyang and Zhang, Xin and Wang, Ziyuan and Jiang, Minqi and Nie, Jinran and Ding, Yuxuan and Yue, Jianwei and Wu, Yupeng},
  title   = {How Close Is {ChatGPT} to Human Experts? Comparison Corpus, Evaluation, and Detection},
  journal = {arXiv preprint arXiv:2301.07597},
  year    = {2023}
}

@misc{b5,
  author = {{OpenAI}},
  title  = {New {AI} Classifier for Indicating {AI}-Written Text},
  month  = jan,
  year   = {2023},
  url    = {https://openai.com/index/new-ai-classifier-for-indicating-ai-written-text/},
  note   = {Accessed: Jul. 22, 2026}
}

@misc{b6, 
publisher = {GPTZero}, 
url = {https://gptzero.me}, 
year = {2023}, 
author = {Tian, Edward and Cui, Alexander}, 
title = {{GPTZero}: Towards Detection of {AI}-Generated Text Using Zero-Shot and Supervised Methods}
}

@misc{openai_roberta_detector,
  author       = {{OpenAI}},
  title        = {{RoBERTa} Base {OpenAI} Detector},
  howpublished = {Hugging Face Model Card},
  year         = {2019},
  url          = {https://huggingface.co/openai-community/roberta-base-openai-detector},
  note         = {Accessed: Jul. 22, 2026}
}

@inproceedings{radar,
  author    = {Hu, Xiaomeng and Chen, Pin-Yu and Ho, Tsung-Yi},
  title     = {{RADAR}: Robust {AI}-Text Detection via Adversarial Learning},
  booktitle = {Advances in Neural Information Processing Systems},
  volume    = {36},
  pages     = {15077--15095},
  year      = {2023}
}

@inproceedings{detectgpt,
  author    = {Mitchell, Eric and Lee, Yoonho and Khazatsky, Alexander and Manning, Christopher D. and Finn, Chelsea},
  title     = {{DetectGPT}: Zero-Shot Machine-Generated Text Detection Using Probability Curvature},
  booktitle = {Proceedings of the 40th International Conference on Machine Learning},
  series    = {Proceedings of Machine Learning Research},
  volume    = {202},
  pages     = {24950--24962},
  publisher = {PMLR},
  year      = {2023}
}

@inproceedings{fastdetectgpt,
  author    = {Bao, Guangsheng and Zhao, Yanbin and Teng, Zhiyang and Yang, Linyi and Zhang, Yue},
  title     = {{Fast-DetectGPT}: Efficient Zero-Shot Detection of Machine-Generated Text via Conditional Probability Curvature},
  booktitle = {Proceedings of the International Conference on Learning Representations},
  year      = {2024},
  url       = {https://openreview.net/forum?id=Bpcgcr8E8Z}
}

@inproceedings{lastde,
  author    = {Xu, Yihuai and Wang, Yongwei and Bi, Yifei and Cao, Huangsen and Lin, Zhouhan and Zhao, Yu and Wu, Fei},
  title     = {Training-Free {LLM}-Generated Text Detection by Mining Token Probability Sequences},
  booktitle = {Proceedings of the International Conference on Learning Representations},
  year      = {2025},
  url       = {https://openreview.net/forum?id=vo4AHjowKi}
}

@inproceedings{dnallm,
  author    = {Zhu, Xiaowei and Ren, Yubing and Fang, Fang and Tan, Qingfeng and Wang, Shi and Cao, Yanan},
  title     = {{DNA-DetectLLM}: Unveiling {AI}-Generated Text via a {DNA}-Inspired Mutation-Repair Paradigm},
  booktitle = {Advances in Neural Information Processing Systems},
  volume    = {38},
  year      = {2025},
  doi = {10.52202/085713-0065}
}

@inproceedings{detectrouter,
  author    = {Sun, Ke and Bao, Guangsheng and Cui, Han and Zhang, Yue},
  title     = {Minimizing Mismatch Risk: A Prototype-Based Routing Framework for Zero-Shot {LLM}-Generated Text Detection},
  booktitle = {Proceedings of the 43rd International Conference on Machine Learning},
  series    = {Proceedings of Machine Learning Research},
  volume    = {306},
  pages     = {116395--116421},
  publisher = {PMLR},
  year      = {2026},
  url       = {https://proceedings.mlr.press/v306/sun26b.html}
}

@article{repreguard,
  author    = {Chen, Xin and Wu, Junchao and Yang, Shu and Zhan, Runzhe and Wu, Zeyu and Luo, Ziyang and Wang, Di and Yang, Min and Chao, Lidia S. and Wong, Derek F.},
  title     = {{RepreGuard}: Detecting {LLM}-Generated Text by Revealing Hidden Representation Patterns},
  journal   = {Transactions of the Association for Computational Linguistics},
  volume    = {13},
  pages     = {1812--1831},
  publisher = {MIT Press},
  year      = {2025},
  doi       = {10.1162/tacl.a.61}
}

@article{b13,
  author  = {Chen, Yutian and Kang, Hao and Zhai, Vivian and Li, Liangze and Singh, Rita and Raj, Bhiksha},
  title   = {{GPT-Sentinel}: Distinguishing Human and {ChatGPT} Generated Content},
  journal = {arXiv preprint arXiv:2305.07969},
  year    = {2023}
}

@article{b14,
  author  = {Liu, Yinhan and Ott, Myle and Goyal, Naman and Du, Jingfei and Joshi, Mandar and Chen, Danqi and Levy, Omer and Lewis, Mike and Zettlemoyer, Luke and Stoyanov, Veselin},
  title   = {{RoBERTa}: A Robustly Optimized {BERT} Pretraining Approach},
  journal = {arXiv preprint arXiv:1907.11692},
  year    = {2019}
}

@article{b15,
  author  = {Raffel, Colin and Shazeer, Noam and Roberts, Adam and Lee, Katherine and Narang, Sharan and Matena, Michael and Zhou, Yanqi and Li, Wei and Liu, Peter J.},
  title   = {Exploring the Limits of Transfer Learning with a Unified Text-to-Text Transformer},
  journal = {Journal of Machine Learning Research},
  volume  = {21},
  number  = {140},
  pages   = {1--67},
  year    = {2020}
}

@inproceedings{b16,
  author    = {Liu, Xiaoming and Zhang, Zhaohan and Wang, Yichen and Pu, Hang and Lan, Yu and Shen, Chao},
  title     = {{CoCo}: Coherence-Enhanced Machine-Generated Text Detection Under Low Resource With Contrastive Learning},
  booktitle = {Proceedings of the 2023 Conference on Empirical Methods in Natural Language Processing},
  address   = {Singapore},
  publisher = {Association for Computational Linguistics},
  pages     = {16167--16188},
  month     = dec,
  year      = {2023},
  doi       = {10.18653/v1/2023.emnlp-main.1005}
}

@inproceedings{b17,
  author    = {Wu, Kangxi and Pang, Liang and Shen, Huawei and Cheng, Xueqi and Chua, Tat-Seng},
  title     = {{LLMDet}: A Third Party Large Language Models Generated Text Detection Tool},
  booktitle = {Findings of the Association for Computational Linguistics: EMNLP 2023},
  address   = {Singapore},
  publisher = {Association for Computational Linguistics},
  pages     = {2113--2133},
  month     = dec,
  year      = {2023},
  doi       = {10.18653/v1/2023.findings-emnlp.139}
}

@inproceedings{b18,
  author    = {Tian, Yuchuan and Chen, Hanting and Wang, Xutao and Bai, Zheyuan and Zhang, Qinghua and Li, Ruifeng and Xu, Chao and Wang, Yunhe},
  title     = {Multiscale Positive-Unlabeled Detection of {AI}-Generated Texts},
  booktitle = {Proceedings of the International Conference on Learning Representations},
  year      = {2024},
  url       = {https://openreview.net/forum?id=5Lp6qU9hzV}
}

@inproceedings{b20,
  author    = {Gehrmann, Sebastian and Strobelt, Hendrik and Rush, Alexander M.},
  title     = {{GLTR}: Statistical Detection and Visualization of Generated Text},
  booktitle = {Proceedings of the 57th Annual Meeting of the Association for Computational Linguistics: System Demonstrations},
  address   = {Florence, Italy},
  publisher = {Association for Computational Linguistics},
  pages     = {111--116},
  month     = jul,
  year      = {2019},
  doi       = {10.18653/v1/P19-3019}
}

@inproceedings{b21,
  author    = {Su, Jinyan and Zhuo, Terry Yue and Wang, Di and Nakov, Preslav},
  title     = {{DetectLLM}: Leveraging Log Rank Information for Zero-Shot Detection of Machine-Generated Text},
  booktitle = {Findings of the Association for Computational Linguistics: EMNLP 2023},
  address   = {Singapore},
  publisher = {Association for Computational Linguistics},
  pages     = {12395--12412},
  month     = dec,
  year      = {2023},
  doi       = {10.18653/v1/2023.findings-emnlp.827}
}

@inproceedings{b22,
  author    = {Yang, Xianjun and Cheng, Wei and Wu, Yue and Petzold, Linda Ruth and Wang, William Yang and Chen, Haifeng},
  title     = {{DNA-GPT}: Divergent N-Gram Analysis for Training-Free Detection of {GPT}-Generated Text},
  booktitle = {Proceedings of the International Conference on Learning Representations},
  year      = {2024},
  url       = {https://openreview.net/forum?id=Xlayxj2fWp}
}

@inproceedings{binoculars,
  author    = {Hans, Abhimanyu and Schwarzschild, Avi and Cherepanova, Valeriia and Kazemi, Hamid and Saha, Aniruddha and Goldblum, Micah and Geiping, Jonas and Goldstein, Tom},
  title     = {Spotting {LLMs} with Binoculars: Zero-Shot Detection of Machine-Generated Text},
  booktitle = {Proceedings of the 41st International Conference on Machine Learning},
  series    = {Proceedings of Machine Learning Research},
  volume    = {235},
  pages     = {17519--17537},
  publisher = {PMLR},
  year      = {2024}
}

@inproceedings{b24,
  author    = {Tang, Tianyi and Luo, Wenyang and Huang, Haoyang and Zhang, Dongdong and Wang, Xiaolei and Zhao, Wayne Xin and Wei, Furu and Wen, Ji-Rong},
  title     = {Language-Specific Neurons: The Key to Multilingual Capabilities in Large Language Models},
  booktitle = {Proceedings of the 62nd Annual Meeting of the Association for Computational Linguistics (Volume 1: Long Papers)},
  address   = {Bangkok, Thailand},
  publisher = {Association for Computational Linguistics},
  pages     = {5701--5715},
  month     = aug,
  year      = {2024},
  doi       = {10.18653/v1/2024.acl-long.309}
}

@inproceedings{b25,
  author    = {Tak, Ala N. and Banayeeanzade, Amin and Bolourani, Anahita and Kian, Mina and Jia, Robin and Gratch, Jonathan},
  title     = {Mechanistic Interpretability of Emotion Inference in Large Language Models},
  booktitle = {Findings of the Association for Computational Linguistics: ACL 2025},
  address   = {Vienna, Austria},
  publisher = {Association for Computational Linguistics},
  pages     = {13090--13120},
  month     = jul,
  year      = {2025},
  doi       = {10.18653/v1/2025.findings-acl.679}
}

@article{qwen3,
  author  = {Yang, An and others},
  title   = {{Qwen3} Technical Report},
  journal = {arXiv preprint arXiv:2505.09388},
  year    = {2025}
}

@article{llama,
  author  = {Grattafiori, Aaron and others},
  title   = {The {Llama 3} Herd of Models},
  journal = {arXiv preprint arXiv:2407.21783},
  year    = {2024}
}

@article{mistral,
  author  = {Jiang, Albert Q. and others},
  title   = {{Mistral 7B}},
  journal = {arXiv preprint arXiv:2310.06825},
  year    = {2023}
}

@article{internlm,
  author  = {Cai, Zheng and others},
  title   = {{InternLM2} Technical Report},
  journal = {arXiv preprint arXiv:2403.17297},
  year    = {2024}
}

@article{qwen2p5,
  author  = {{Qwen} and others},
  title   = {{Qwen2.5} Technical Report},
  journal = {arXiv preprint arXiv:2412.15115},
  year    = {2024}
}

@article{yi,
  author  = {{01.AI} and others},
  title   = {{Yi}: Open Foundation Models by {01.AI}},
  journal = {arXiv preprint arXiv:2403.04652},
  year    = {2024}
}

@misc{falcon3,
  author       = {{Falcon-LLM Team}},
  title        = {The {Falcon 3} Family of Open Models},
  howpublished = {Hugging Face Blog},
  month        = dec,
  year         = {2024},
  url          = {https://huggingface.co/blog/falcon3},
  note         = {Accessed: Jul. 22, 2026}
}

@article{gemma2,
  author  = {{Gemma Team} and others},
  title   = {{Gemma 2}: Improving Open Language Models at a Practical Size},
  journal = {arXiv preprint arXiv:2408.00118},
  year    = {2024}
}

@article{gemma3,
  author  = {{Gemma Team} and others},
  title   = {{Gemma 3} Technical Report},
  journal = {arXiv preprint arXiv:2503.19786},
  year    = {2025}
}

@inproceedings{RealDet,
  author    = {Zhu, Xiaowei and Ren, Yubing and Cao, Yanan and Lin, Xixun and Fang, Fang and Li, Yangxi},
  title     = {Reliably Bounding False Positives: A Zero-Shot Machine-Generated Text Detection Framework via Multiscaled Conformal Prediction},
  booktitle = {Proceedings of the 63rd Annual Meeting of the Association for Computational Linguistics (Volume 1: Long Papers)},
  address   = {Vienna, Austria},
  publisher = {Association for Computational Linguistics},
  pages     = {12298--12319},
  month     = jul,
  year      = {2025},
  doi       = {10.18653/v1/2025.acl-long.601}
}

@inproceedings{xsum,
  author    = {Narayan, Shashi and Cohen, Shay B. and Lapata, Mirella},
  title     = {Don't Give Me the Details, Just the Summary! Topic-Aware Convolutional Neural Networks for Extreme Summarization},
  booktitle = {Proceedings of the 2018 Conference on Empirical Methods in Natural Language Processing},
  address   = {Brussels, Belgium},
  publisher = {Association for Computational Linguistics},
  pages     = {1797--1807},
  month     = oct # {--} # nov,
  year      = {2018},
  doi       = {10.18653/v1/D18-1206}
}

@inproceedings{writing,
  author    = {Fan, Angela and Lewis, Mike and Dauphin, Yann},
  title     = {Hierarchical Neural Story Generation},
  booktitle = {Proceedings of the 56th Annual Meeting of the Association for Computational Linguistics (Volume 1: Long Papers)},
  address   = {Melbourne, Australia},
  publisher = {Association for Computational Linguistics},
  pages     = {889--898},
  month     = jul,
  year      = {2018},
  doi       = {10.18653/v1/P18-1082}
}

@misc{arxiv,
  author       = {Paul, Sayak and Rakshit, Soumik},
  title        = {{arXiv} Paper Abstracts},
  howpublished = {Kaggle Dataset},
  year         = {2021},
  url          = {https://www.kaggle.com/datasets/spsayakpaul/arxiv-paper-abstracts},
  note         = {Accessed: Jul. 22, 2026}
}

@article{b36,
  author  = {Fawcett, Tom},
  title   = {An Introduction to {ROC} Analysis},
  journal = {Pattern Recognition Letters},
  volume  = {27},
  number  = {8},
  pages   = {861--874},
  year    = {2006},
  doi     = {10.1016/j.patrec.2005.10.010}
}

@inproceedings{Remodetect,
  author    = {Lee, Hyunseok and Tack, Jihoon and Shin, Jinwoo},
  title     = {{ReMoDetect}: Reward Models Recognize Aligned {LLM}'s Generations},
  booktitle = {Advances in Neural Information Processing Systems},
  volume    = {37},
  pages     = {2886--2913},
  year      = {2024},
  doi       = {10.52202/079017-0095}
}

@inproceedings{TextFluoroscopy,
  author    = {Yu, Xiao and Chen, Kejiang and Yang, Qi and Zhang, Weiming and Yu, Nenghai},
  title     = {Text Fluoroscopy: Detecting {LLM}-Generated Text through Intrinsic Features},
  booktitle = {Proceedings of the 2024 Conference on Empirical Methods in Natural Language Processing},
  address   = {Miami, FL, USA},
  publisher = {Association for Computational Linguistics},
  pages     = {15838--15846},
  month     = nov,
  year      = {2024},
  doi       = {10.18653/v1/2024.emnlp-main.885}
}

@article{AMI_survey,
  author  = {Zhang, Hengyuan and others},
  title   = {Locate, Steer, and Improve: A Practical Survey of Actionable Mechanistic Interpretability in Large Language Models},
  journal = {arXiv preprint arXiv:2601.14004},
  year    = {2026}
}

@article{SparseProbing,
  author  = {Gurnee, Wes and Nanda, Neel and Pauly, Matthew and Harvey, Katherine and Troitskii, Dmitrii and Bertsimas, Dimitris},
  title   = {Finding Neurons in a Haystack: Case Studies with Sparse Probing},
  journal = {arXiv preprint arXiv:2305.01610},
  year    = {2023}
}

@inproceedings{squad,
  author    = {Rajpurkar, Pranav and Zhang, Jian and Lopyrev, Konstantin and Liang, Percy},
  title     = {{SQuAD}: 100,000+ Questions for Machine Comprehension of Text},
  booktitle = {Proceedings of the 2016 Conference on Empirical Methods in Natural Language Processing},
  address   = {Austin, TX, USA},
  publisher = {Association for Computational Linguistics},
  pages     = {2383--2392},
  month     = nov,
  year      = {2016},
  doi       = {10.18653/v1/D16-1264}
}

@inproceedings{m4gtbench,
  author    = {Wang, Yuxia and Mansurov, Jonibek and Ivanov, Petar and Su, Jinyan and Shelmanov, Artem and Tsvigun, Akim and Afzal, Osama Mohammed and Mahmoud, Tarek and Puccetti, Giovanni and Arnold, Thomas and Aji, Alham Fikri and Habash, Nizar and Gurevych, Iryna and Nakov, Preslav},
  title     = {{M4GT-Bench}: Evaluation Benchmark for Black-Box Machine-Generated Text Detection},
  booktitle = {Proceedings of the 62nd Annual Meeting of the Association for Computational Linguistics (Volume 1: Long Papers)},
  address   = {Bangkok, Thailand},
  publisher = {Association for Computational Linguistics},
  pages     = {3964--3992},
  month     = aug,
  year      = {2024},
  doi       = {10.18653/v1/2024.acl-long.218}
}

@inproceedings{imbd,
  title     = {Imitate Before Detect: Aligning Machine Stylistic Preference for Machine-Revised Text Detection},
  author    = {Jiaqi Chen and Xiaoye Zhu and Tianyang Liu and Ying Chen and Xinhui Chen and Yiwen Yuan and Chak Tou Leong and Zuchao Li and Tang Long and Lei Zhang and Chenyu Yan and Guanghao Mei and Jie Zhang and Lefei Zhang},
  booktitle = {Proceedings of the AAAI Conference on Artificial Intelligence},
  volume    = {39},
  number    = {22},
  pages     = {23559--23567},
  year      = {2025},
  doi       = {10.1609/aaai.v39i22.34525}
}

%








\end{document}